%% file: main.tex
\documentclass[10pt,twocolumn,letterpaper]{article}

\usepackage[pagenumbers]{cvpr} 

\input{preamble}

\definecolor{cvprblue}{rgb}{0.21,0.49,0.74}
\usepackage[pagebackref,breaklinks,colorlinks,allcolors=cvprblue]{hyperref}

\def\confName{CVPR}
\def\confYear{2027}

\title{See, Plan, Act: Aligning Task Progress and Action Execution in GUI Reinforcement Learning}

\author{
Run Liu\textsuperscript{1,2*}\quad
Jiaxin Guo\textsuperscript{3*}\quad
Zhongwang Lun\textsuperscript{4}\quad
Haosen Dong\textsuperscript{5}\quad
Xuyi Yang\textsuperscript{6}\\
Chenxu Zhang\textsuperscript{7}\quad
KaiKai Wang\textsuperscript{8}\quad
Chen Yao\textsuperscript{8}\quad
Xiaobin Hu\textsuperscript{2$\dagger$}\\[4pt]
{\normalsize
\textsuperscript{1}Shanghai Jiao Tong University\quad
\textsuperscript{2}National University of Singapore\quad
\textsuperscript{3}Fudan University}\\
{\normalsize
\textsuperscript{4}Independent Researcher\quad
\textsuperscript{5}University of Science and Technology of China}\\
{\normalsize
\textsuperscript{6}The Hong Kong University of Science and Technology\quad
\textsuperscript{7}Imperial College London\quad
\textsuperscript{8}Ant Group}
}

\begin{document}
\maketitle
{\let\thefootnote\relax\begin{NoHyper}\footnotetext{\textsuperscript{*}Equal contribution.\quad \textsuperscript{$\dagger$}Corresponding author.}\end{NoHyper}}
\input{sections/00_abstract}

\input{sections/01_introduction}
\input{sections/02_related_work}
\input{sections/03_method}

\input{sections/04_experiments}

\input{sections/06_conclusion}
{
    \small
    \bibliographystyle{ieeenat_fullname}
    \bibliography{references}
}

\input{sections/07_appendix}
\end{document}

%% file: preamble.tex
\newcommand{\method}{\textsc{SPACE}}

\usepackage{booktabs,tabularx, multirow,colortbl}
\usepackage{pifont}
\usepackage{graphicx}
\usepackage[table]{xcolor}

\makeatletter
\renewcommand{\paragraph}{%
  \@startsection{paragraph}{4}{\z@}%
    {0.5em \@plus 0.1em \@minus 0.1em}%
    {-1em}%
    {\normalfont\normalsize\bfseries}%
}
\makeatother

\usepackage{tikz}
\usepackage[most]{tcolorbox}
\newcommand{\insightbulb}{%
  \begin{tikzpicture}[baseline=-0.55ex, scale=0.13, line width=0.55pt, line cap=round, line join=round]
    \draw[black!80] (0,2.05) -- (0,2.55);
    \draw[black!80] (1.45,1.45) -- (1.82,1.82);
    \draw[black!80] (-1.45,1.45) -- (-1.82,1.82);
    \draw[black!80] (1.95,0.15) -- (2.45,0.15);
    \draw[black!80] (-1.95,0.15) -- (-2.45,0.15);
    \filldraw[fill=yellow!78!orange, draw=black!85]
      (-0.62,-0.95) .. controls (-0.65,-0.45) and (-1.35,-0.15) .. (-1.35,0.55)
      arc (180:0:1.35)
      .. controls (1.35,-0.15) and (0.65,-0.45) .. (0.62,-0.95) -- cycle;
    \draw[orange!75!black, line width=0.45pt] (-0.32,-0.9) -- (-0.22,0.15) -- (0,-0.05) -- (0.22,0.15) -- (0.32,-0.9);
    \filldraw[fill=black!22, draw=black!85] (-0.58,-0.95) rectangle (0.58,-1.55);
    \draw[black!80, line width=0.4pt] (-0.58,-1.25) -- (0.58,-1.25);
    \filldraw[fill=black!55, draw=black!85] (-0.32,-1.55) arc (180:360:0.32 and 0.24) -- cycle;
  \end{tikzpicture}%
}
\newtcolorbox{insightbox}{
  enhanced,
  colback={rgb,255:red,241;green,245;blue,249},
  colframe={rgb,255:red,148;green,156;blue,164},
  boxrule=0.85pt,
  arc=4.5pt,
  left=6pt, right=6pt, top=5pt, bottom=5pt,
  before skip=5pt, after skip=5pt
}

%% file: sections/00_abstract.tex
\begin{abstract}
Reinforcement learning (RL) enables GUI agents to learn to complete multi-step tasks using binary task-completion rewards. However, in long-horizon GUI tasks, outcome-based GRPO can reinforce incorrect actions in successful rollouts and penalize useful steps in failed ones. Moreover, identical terminal rewards within a rollout group yield zero advantages. Although step-level process rewards provide finer feedback, auxiliary models add training overhead, and shared step advantages still assign identical credit to sound planning and faulty execution. 
We propose \textbf{\method{}} (See--Plan--Act Credit Assignment), a fine-grained credit assignment method that requires no additional evaluation models. It uses evidence from online rollouts (\textbf{See}) to assign credit across steps based on task progress (\textbf{Plan}) and calibrate action updates using visual execution feedback within each step (\textbf{Act}).
Trained on 844 GUI tasks that we construct with executable state checks and evaluated across four interactive mobile benchmarks, \method{} stabilizes RL training at 4B and improves average task success over GRPO by 14.3 and 5.7 percentage points at 4B and 9B, respectively. At 9B, it exceeds the reported performance of all compared models across the four benchmarks. Code and training data are available at \url{https://github.com/lrandirene/SPACE-GUI}.

\end{abstract}

%% file: sections/01_introduction.tex
\section{Introduction}
\label{sec:intro}

\begin{figure}[t]
    \centering
    \includegraphics[width=\columnwidth]{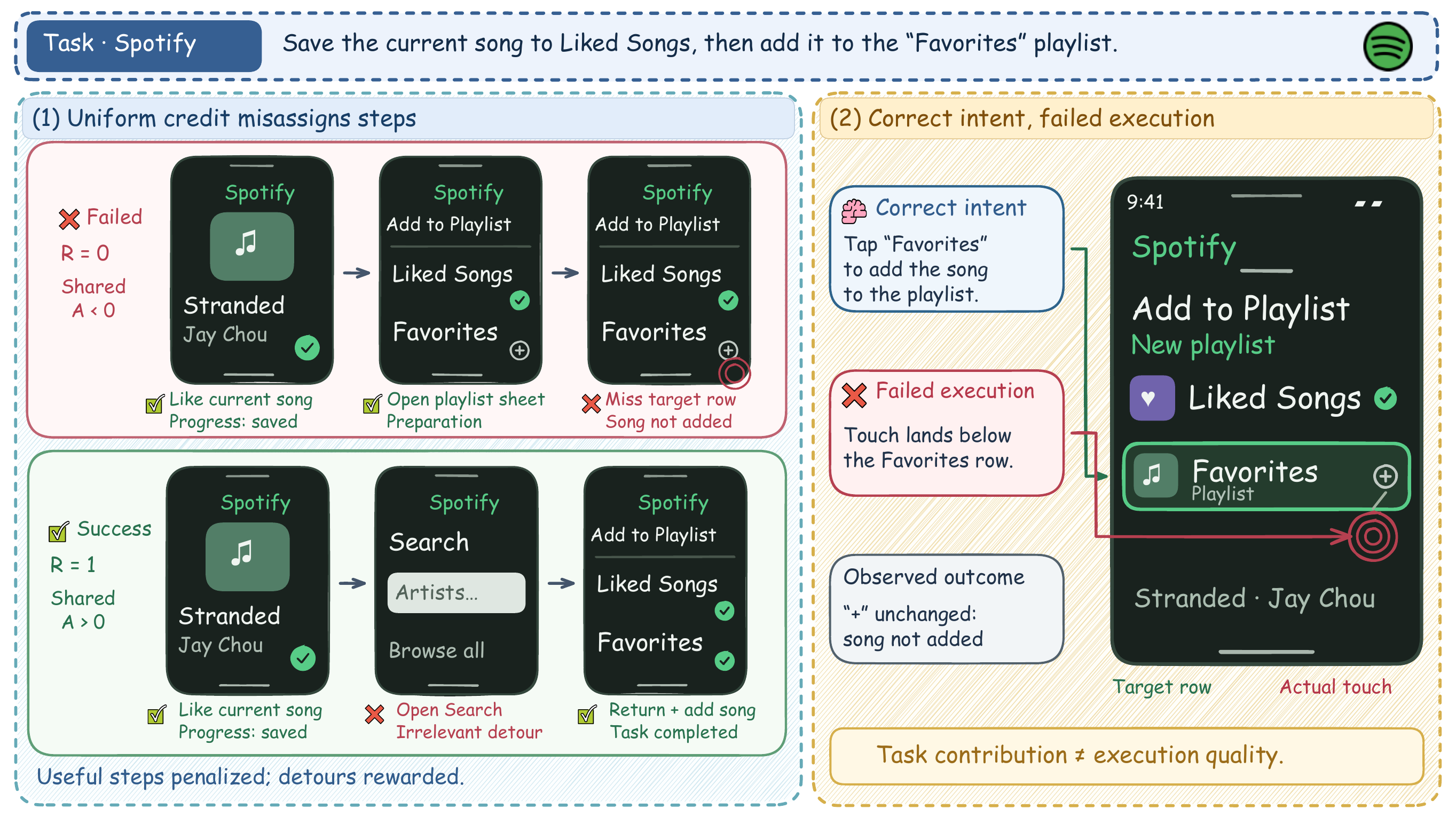}
    \caption{\textbf{Two credit-assignment challenges in long-horizon GUI RL.}
    \ding{182}~\textbf{Across steps (left):} a shared outcome advantage
    penalizes valid progress and preparation in a failed trajectory ($R=0$)
    while rewarding an irrelevant detour in a successful one ($R=1$).
    \ding{183}~\textbf{Within each step (right):} a single step score mixes a
    correct plan with a missed touch execution.}
    \label{fig:mobilegym_motivation}
\end{figure}

Recent advances in multimodal large language models (MLLMs)
\citep{qwen25vl,internvl3,qwen3vl,qwen35} have driven rapid progress in
graphical user interface (GUI) automation, enabling agents to complete
multi-step tasks on digital screens
\citep{appagent,mobileagent,cogagent,seeclick,aguvis,uitars}.
Following the success of reinforcement learning with verifiable rewards (RLVR) in reasoning \citep{deepseekmath,deepseekr1}, recent work adopts this paradigm for interactive GUI tasks \citep{androidworld,osworld,uir1,guir1,infiguir1,digirl,arpo,uitars2}, where agents learn from binary task-completion signals without step-level annotations. 

However, long-horizon GUI tasks require preparatory actions, recovery
from mistakes, and precise execution~\citep{openmobile2}, while final
success or failure alone provides limited guidance on which decisions
and actions should be reinforced.
This raises a central question for outcome-based RL:
\begin{insightbox}
\itshape
\insightbulb\enspace
\textbf{Question.}
How can RL assign accurate credit both across interaction steps
and within each step?
\end{insightbox}

Answering this question first requires distinguishing the contributions
of individual steps.
Failed attempts can contain useful progress, while successful ones may
include detours and regressions; a shared outcome advantage cannot
distinguish these contributions~\citep{salt},
as shown in \cref{fig:mobilegym_motivation} (left).
In outcome-based GRPO~\citep{deepseekmath}, identical rewards within a
group yield zero outcome advantages, even when trajectories achieve
different degrees of partial progress~\citep{guisage}.
Existing approaches provide finer-grained feedback through learned
critics~\citep{digiq}, process reward models~\citep{webshepherd}, or
credit assignment based on shared states and subgoal
milestones~\citep{gigpo,admire}, but face modeling overhead or limitations in feedback reliability.
Beyond obtaining intermediate feedback, a central design question is
how to distribute it: preparatory actions such as opening a menu may
only prove useful later, whereas actions that undo completed work
should receive direct penalties.
Step-level credit must therefore connect subsequent progress to
earlier preparation while distinguishing progress from regression.

Even with accurate step-level credit, planning and execution within
a response may require different credit.
GUI agents generate both a plan describing the intended operation and
an action specifying coordinates or text arguments; a correct plan can
still be executed incorrectly through a misplaced tap, as shown in \cref{fig:mobilegym_motivation} (right).
Assigning the same advantage to the entire response conflates
execution errors with planning quality.
Spatial reward modeling~\citep{guig2} and token-energy-based
reweighting~\citep{actfocus} offer finer-grained training signals,
but the former relies on target-location annotations, while the latter
uses model-internal statistics rather than direct execution feedback.
Execution feedback should therefore be interpreted in the context of
task contribution: accurately clicking a control unrelated to the task
does not justify reinforcing that step.
Task contribution and execution quality require distinct judgments.
Credit assignment should track how operations advance the task and
whether actions fulfill their plans.
Task credit determines the update direction, while execution feedback
calibrates the magnitude of action updates.

Building on this insight, we propose \textbf{\method{}} (\emph{See--Plan--Act Credit assignment}), a two-level RL framework for long-horizon GUI agents (\cref{fig:see_plan_act}).
We collect two complementary signals from online rollouts (\textbf{See}):
executable state checks track task progress, while before-and-after
screenshots provide visual evidence of action execution.
These signals support task credit assignment across steps and action
reweighting within each step, respectively.

For task credit assignment across steps (\textbf{Plan}), the key is
to identify which operations contribute to subsequent progress.
\method{} marks subgoal attainment and reversal as progress anchors:
positive progress is distributed backward within each anchor segment
with temporal decay, crediting preparatory steps, while regressions
are penalized at the step where they occur.
This progress credit is combined with the outcome advantage to form
each step's base advantage, retaining intermediate progress information
that terminal outcomes alone cannot distinguish.

Building on these base advantages, \method{} further adjusts action
credit within each step according to execution quality (\textbf{Act}).
We reuse the rollout policy, held fixed within each batch, to judge
whether an action fulfills its stated plan from before--after
screenshots.
High-confidence feedback adjusts the magnitude of action-token
advantages while preserving their signs and leaving plan-token
advantages unchanged.
Execution feedback thus refines action updates without overriding
the update direction determined by task credit.
Both mechanisms operate only during training.
Our contributions are threefold:
\begin{itemize}
    \item \textbf{Two-level See--Plan--Act credit assignment framework.}
    We propose \method{}, which combines task credit assignment across steps with execution feedback within each step for long-horizon GUI RL, requiring no additional evaluation models.
    \item \textbf{Progress-anchor credit assignment and sign-preserving action reweighting.}
    We distribute progress credit backward to preparatory steps and penalize regressions locally, combining this credit with terminal advantages to form step-level base advantages. Execution feedback further reweights action-token advantages while preserving their signs and leaving plan-token advantages unchanged.
    \item \textbf{Verifiable GUI task suite and broad evaluation.}
    We construct 844 verifiable GUI training tasks with executable state checks, including multi-goal tasks. Experiments across four interactive mobile benchmarks demonstrate stable RL training at 4B and a 5.7-percentage-point improvement in average task success over GRPO at 9B. The 9B model achieves 78.2\% Pass@1 on AndroidWorld, surpassing MAI-UI-235B-A22B.
\end{itemize}

%% file: sections/02_related_work.tex
\section{Related Work}
\label{sec:related}

\noindent\textbf{GUI Agents.}
GUI agents interpret screenshots and execute actions to complete user tasks.
Early frameworks combine general-purpose vision-language models with app
exploration or visual perception tools for mobile planning and execution
\citep{appagent,mobileagent}.
GUI-specific models improve screen understanding and grounding
\citep{cogagent,seeclick,uground} and support cross-platform action prediction
\citep{osatlas}.
ShowUI unifies visual perception and action generation \citep{showui}, while
Aguvis and UI-TARS integrate reasoning into end-to-end GUI policies
\citep{aguvis,uitars}.
Recent open-weight GUI agents improve multi-app navigation through large-scale
training \citep{mr_maiui,mr_uivenus15,mr_guiowl15}.
Task and trajectory synthesis expands mobile GUI training data
\citep{mr_openmobile1}.
Evaluation has expanded from static grounding benchmarks to interactive GUI
benchmarks \citep{osworld,androidworld,mobileworld}.
Scalable mobile environments provide parallel rollouts and executable state
checks for evaluation and online reinforcement learning
\citep{mobilegym,openmobile2}.

\noindent\textbf{Reinforcement Learning for GUI Agents.}
GUI agents use Group Relative Policy Optimization (GRPO) to learn from
verifiable rewards \citep{deepseekmath}.
Rule-based rewards and reasoning supervision improve action-type and argument
prediction \citep{uir1,guir1,infiguir1}.
Grounding methods refine localization through bounding-box and Gaussian
rewards, difficulty-aware weighting, and self-evolutionary training
\citep{guig1,guig2,guic2,segui}.
For multi-step GUI tasks, value-guided learning and online multi-turn
optimization improve policies \citep{digirl,digiq,uitars2}, aided by
asynchronous rollouts and unified training frameworks \citep{dartgui,clawgui}.
To enrich training signals, self-explanations guide all-failure groups
\citep{guisage}, while cross-trajectory self-distillation transfers
successful experience to failed attempts \citep{uivoyager}.
Grounding-based rewards and planner-generated trajectories support
planning-grounding co-evolution \citep{coepg}, while verification rewards and
inference-time action checks improve execution and recovery \citep{verigui}.
Fine-grained credit assignment allocates these signals across steps and
between plan and action tokens.

\noindent\textbf{Credit Assignment in Agentic RL.}
Credit assignment is central to long-horizon GUI learning, allocating sparse,
delayed feedback to steps and output tokens.
\textbf{Across steps.} Auxiliary models provide step-level feedback through
reward estimation, visual assessment, or
model-generated milestones
\citep{webshepherd,guipra,sparl,agentprm_choudhury,agentprm_xi,seekjudge,agpr,admire},
but feedback reliability depends on model judgments and semantic matching.
Methods without auxiliary evaluators estimate step-level advantages
through trajectory grouping, trajectory graphs, or representation clustering
\citep{gigpo,salt,ecpo,bipace}, but depend on group comparability and sample
coverage.
\textbf{Within each step.} Teacher models use target boxes or subsequent
demonstration screenshots for distillation
\citep{guisd,ghd}, requiring privileged visual information during training.
Spatial credit assignment and token reweighting in SFT and RL further refine
updates \citep{sca,guilibra,actfocus}, but rely primarily on spatial annotations,
token types, or model statistics, providing an indirect link to actual online
execution quality.
\method{} uses executable task checks to distribute progress credit backward
and penalize regressions locally, crediting preparatory actions for later
progress. Execution feedback scales action advantages, preserving the task
advantage's sign and plan tokens' base advantage, so updates reflect task
contribution and execution quality.

%% file: sections/03_method.tex
\section{Method}
\label{sec:method}

\begin{figure*}[t]
    \centering
    \includegraphics[width=\textwidth]{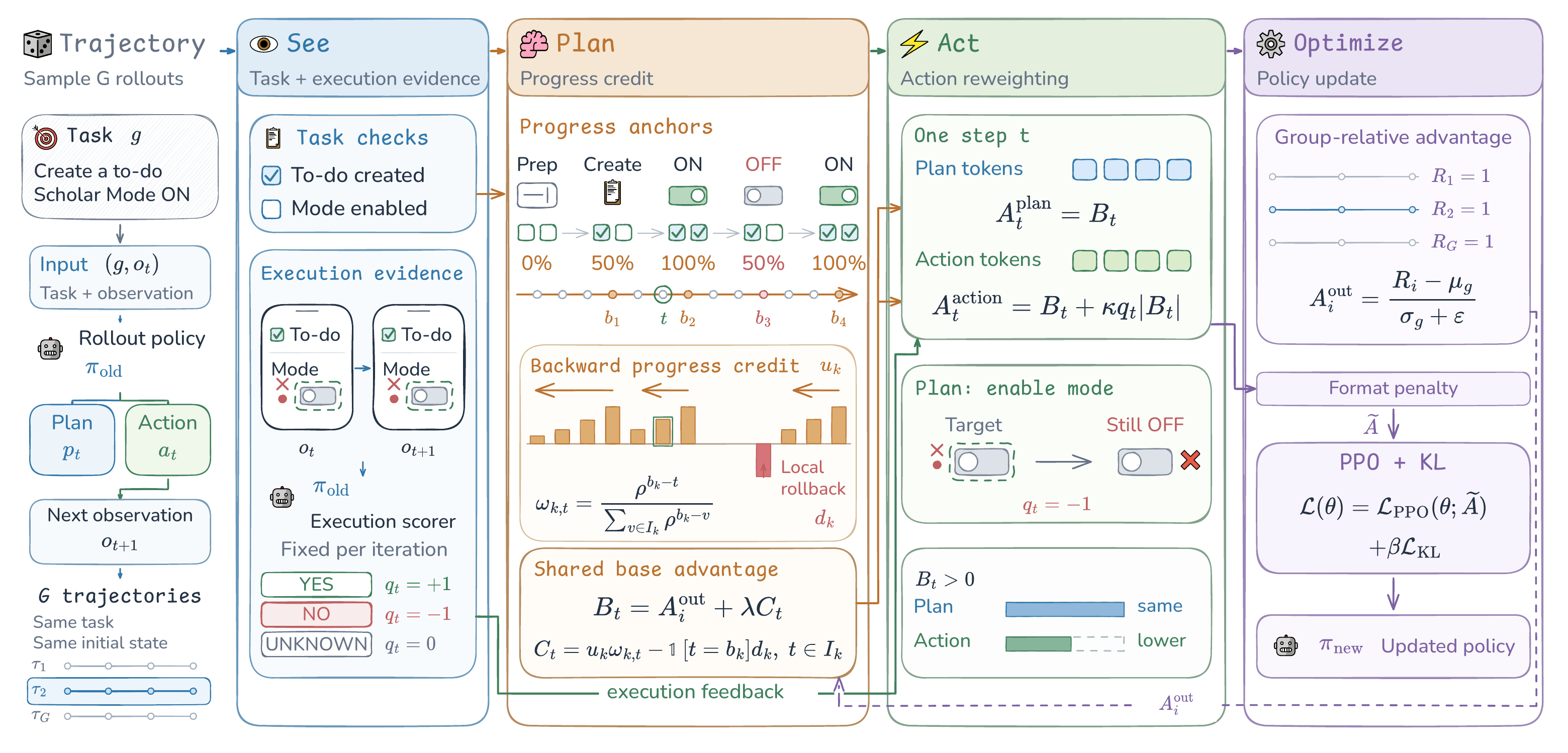}
    \caption{\textbf{Overview of the two-level credit assignment.}
    Progress anchors distribute gains across preceding steps and assign
    losses to the steps where they occur. Visual execution evidence
    reweights action tokens within each step before the policy update.}
    \label{fig:see_plan_act}
\end{figure*}

\subsection{Preliminaries}
\label{sec:method_prelim}

\paragraph{Problem Formulation.}
Given an instruction $g$ sampled from a GUI task distribution $\mathcal D$, the agent receives the current screenshot $o_t$ and interaction history $h_t$ at step $t$, forming the context $x_t=(g,o_t,h_t)$. The policy $\pi_\theta$ generates a plan and an action:
\begin{equation}
 y_t=(p_t,a_t)\sim\pi_\theta(\cdot\mid x_t),
 \label{eq:method_interaction}
\end{equation}
where the plan $p_t$ describes the intended next GUI operation and its rationale, and the action $a_t$ is a structured call specifying the action type and arguments, such as click coordinates or input text. Executing $a_t$ produces screenshot $o_{t+1}$, yielding a trajectory $\tau=\{(o_t,p_t,a_t,o_{t+1})\}_{t=1}^{T}$ of length $T$. Interaction ends upon task completion or exhaustion of the action budget. During training, executable state checks provide intermediate task progress and a terminal reward $R(\tau)\in\{0,1\}$, with $1$ indicating success and $0$ indicating failure. The objective is to maximize expected GUI task success:
\begin{equation}
 \max_\theta\;\mathbb E_{g\sim\mathcal D,\,\tau\sim\pi_\theta(\cdot\mid g)}[R(\tau)].
 \label{eq:method_goal}
\end{equation}

\paragraph{Motivation.}
Across steps, GRPO with terminal rewards assigns the same trajectory-level advantage to every GUI action. This can reinforce incorrect actions in successful trajectories and penalize actions that make progress in failed trajectories. Preparatory actions, such as opening a page or expanding a menu, contribute to later progress, while actions that undo completed task conditions cause local regressions. These contributions call for finer-grained credit assignment along the trajectory. Within a step, the plan may identify the correct target element while the action misses it because of a coordinate error. Giving both outputs the same advantage assigns the same credit to the correct plan and the incorrectly executed action. We therefore use actual execution feedback to adjust action-token advantages according to execution quality.

\paragraph{Two-Level Credit Assignment.}
We divide the method into two parts: credit assignment across steps (\cref{sec:method_progress}), which distributes positive credit from progress over preceding interaction segments and assigns negative credit from regression to the current step, crediting preparation and penalizing regressions locally; and action reweighting within each step (\cref{sec:method_execution}), which adjusts action-token advantages based on execution feedback to provide targeted supervision for execution errors. Both signals enter a unified policy optimization objective (\cref{sec:method_optimization}).

\subsection{Progress-Based Credit Assignment}
\label{sec:method_progress}

As illustrated in \cref{fig:see_plan_act}, we identify progress anchors from changes in task conditions and divide the GUI interaction trajectory into segments. Positive credit from progress is distributed backward over the preceding segment, rewarding preparatory operations such as opening a page or expanding a menu. Negative credit from regression is assigned to the current step, providing a local penalty for actions that undo prior progress.

For each task, the environment checker records a condition vector $\mathbf z_t$ after executing step $t$, where $z_{t,j}\in\{0,1\}$ indicates whether task condition $j$ is satisfied, and $\mathbf z_0$ records the initial conditions. With fixed weights $w_j\geq0$ and $\sum_jw_j=1$, task progress is $\Phi_t=\sum_jw_jz_{t,j}$. The checks and weights remain fixed throughout a trajectory. A step $t$ is a progress anchor when $\mathbf z_t\neq\mathbf z_{t-1}$. Let $0=b_0<b_1<\cdots<b_K\leq T$ denote the anchor boundaries, with segment $\mathcal I_k=\{b_{k-1}+1,\ldots,b_k\}$. At anchor $b_k$, we record $u_k$ as the sum of weights of newly satisfied conditions and $d_k$ as the sum of weights of revoked conditions, retaining progress and regression separately.

We distribute $u_k$ over $\mathcal I_k$ using normalized temporal decay weights:
\begin{equation}
 \omega_{k,t}=\frac{\rho^{b_k-t}}
 {\sum_{v=b_{k-1}+1}^{b_k}\rho^{b_k-v}},
 \qquad t\in\mathcal I_k,\quad 0<\rho\leq1.
 \label{eq:method_recency}
\end{equation}
The decay factor $\rho$ controls temporal credit allocation: steps closer to the anchor receive more credit for $\rho<1$, while earlier preparatory steps also receive credit; $\rho=1$ gives uniform allocation. We assign the regression penalty $d_k$ directly to step $b_k$. The resulting step credit is
\begin{equation}
 C_t=\sum_{k=1}^{K}\mathbb I[t\in\mathcal I_k]u_k\omega_{k,t}
      -\sum_{k=1}^{K}\mathbb I[t=b_k]d_k.
 \label{eq:method_credit}
\end{equation}

Since the weights within each segment sum to one, cumulative credit satisfies
\begin{equation}
 \sum_{t=1}^{T}C_t=\sum_{k=1}^{K}(u_k-d_k)=\Phi_T-\Phi_0.
 \label{eq:method_budget}
\end{equation}
Each progress event contributes a total positive credit of $u_k$, and the segment length determines how this credit is distributed. This allocation credits earlier preparation while recording regression and subsequent recovery as separate events. Steps after the final anchor receive $C_t=0$.

Finally, we combine progress credit with the terminal advantage. For the same task instance and initial environment state, we sample $G$ trajectories from $\pi_{\mathrm{old}}$ and compute the GRPO advantage from their terminal rewards~\citep{deepseekmath}:
\begin{equation}
 A_i^{\mathrm{out}}=\frac{R_i-\mu_g}{\sigma_g+\varepsilon},
 \qquad \mu_g=\frac{1}{G}\sum_{i=1}^{G}R_i,
 \label{eq:method_outcome}
\end{equation}
where $R_i=R(\tau_i)$, $\sigma_g$ is the sample standard deviation of the group rewards, and $\varepsilon>0$ is a numerical stability constant. The base advantage at each step is
\begin{equation}
 B_{i,t}=A_i^{\mathrm{out}}+\lambda C_{i,t},\qquad\lambda\geq0,
 \label{eq:method_base}
\end{equation}
where $\lambda$ controls the weight of progress credit. Adding progress credit separately from terminal reward normalization preserves learning signals from intermediate progress, including in groups with identical terminal outcomes. The resulting $B_{i,t}$ provides the base advantage for action reweighting within each step.

\subsection{Execution-Aware Action Reweighting}
\label{sec:method_execution}

Starting from the step-level base advantage $B_t$ in Sec.~\ref{sec:method_progress}, we incorporate execution feedback so that action updates reflect both task contribution and execution quality. For each GUI interaction, we reuse the rollout policy, held fixed for the current batch, to score the actual transition $(o_t,p_t,a_t,o_{t+1})$. The scoring prompt asks whether the action fulfilled the operation specified by the plan, using the before-and-after screenshots, the plan, and the executed action. The scores remain fixed during the policy update.

We normalize the scores over three candidate labels, YES, NO, and UNKNOWN, to obtain label probabilities $P_t$. Confidence thresholds then determine the execution feedback:
\begin{equation}
 q_t=\begin{cases}
 +1,&P_t(\mathrm{YES})\geq\tau_+,\\
 -1,&P_t(\mathrm{NO})\geq\tau_-,\\
 0,&\text{otherwise},
 \end{cases}
 \qquad \tau_+,\tau_-\in(0.5,1].
 \label{eq:method_execution_feedback}
\end{equation}
High-confidence success and failure judgments provide positive and negative execution feedback, respectively. We then define separate advantages for the plan and action:
\begin{equation}
 \begin{aligned}
 A_t^{\mathrm{plan}}&=B_t,\\
 A_t^{\mathrm{action}}&=B_t+\kappa q_t|B_t|,
 \qquad 0\leq\kappa<1.
 \end{aligned}
 \label{eq:method_token_advantage}
\end{equation}

Tokens in the plan use $A_t^{\mathrm{plan}}$, while tokens in the action call and its arguments use $A_t^{\mathrm{action}}$. When $B_t>0$, successful execution strengthens the positive update and failed execution weakens it. When $B_t<0$, failed execution increases the penalty and successful execution reduces it. For $q_t=0$, the base advantage is retained.

The coefficient $\kappa$ controls the strength of execution feedback while preserving the sign of the task advantage. Task credit thus determines the update direction, while execution feedback adjusts the magnitude of action updates, providing targeted supervision for misclicks and other execution errors. The resulting advantages enter the unified policy optimization objective in Sec.~\ref{sec:method_optimization}.

\subsection{Policy Optimization}
\label{sec:method_optimization}

We assign $A_t^{\mathrm{plan}}$ and $A_t^{\mathrm{action}}$ to their respective output tokens, denoting the advantage of token $k$ at step $t$ by $A_{t,k}$. We then apply a format penalty, $\widetilde A_{t,k}=A_{t,k}-\eta f_t$, where $f_t=1$ if action parsing fails and $f_t=0$ otherwise, and $\eta\geq0$ is the penalty coefficient.

The unified optimization objective is
\begin{equation}
 \mathcal L(\theta)
 =\mathcal L_{\mathrm{PPO}}(\theta;\widetilde A)
 +\beta\mathcal L_{\mathrm{KL}}(\pi_\theta\Vert\pi_{\mathrm{ref}}),
 \label{eq:method_objective}
\end{equation}
where $\pi_{\mathrm{ref}}$ is a frozen reference policy and $\beta$ is the KL coefficient. PPO controls the update magnitude through probability-ratio clipping~\citep{ppo}, with dual clipping for negative advantages. The policy gradient term uses a fixed length normalization constant, while the KL term is averaged over tokens within each response.

At each training iteration, we hold the rollout policy fixed for trajectory generation and execution scoring, and collect multiple trajectories for the same task and initial environment state. We compute $B_t$ from task feedback and $q_t$ from execution feedback, then construct the plan and action advantages and the final token advantages $\widetilde A_{t,k}$. With these advantages held fixed, we update the shared policy parameters and use the updated policy for rollout generation and execution scoring in the next iteration.

%% file: sections/04_experiments.tex
\section{Experiments}
\label{sec:experiments}
\input{table/main_results}

\subsection{Experimental Settings}

\noindent\textbf{Training.}
We use GUI trajectories from OpenMobile-Data-v2~\citep{openmobile2} for supervised fine-tuning to train the model to produce responses with plan and action fields.
We then conduct online RL on our dataset of 844 GUI tasks across 52 apps, including 276 multi-app tasks.
The dataset includes multi-goal tasks and cross-app workflows, with subgoals defined as verifiable business outcomes and executable state checks tracking progress and regressions after each action.
This intermediate feedback, together with terminal rewards, provides training signals for credit assignment across interaction steps.
On Qwen3-VL-4B-Instruct~\citep{qwen3vl} and Qwen3.5-9B~\citep{qwen35}, we compare \method{} with SFT and GRPO~\citep{deepseekmath}; both RL methods use the same SFT initialization and training tasks for each backbone.

\noindent\textbf{Evaluation.}
We evaluate GUI-only performance on four mobile benchmarks: AndroidWorld~\citep{androidworld}, the GUI-only subset of MobileWorld~\citep{mobileworld}, MobileGym~\citep{mobilegym}, and MobileGym++~\citep{openmobile2}.
We report Pass@1 and Pass@3 on AndroidWorld; task success rate on MobileWorld; and goal-attainment success rate (SR) and progress rate (PR) on MobileGym and MobileGym++.
\Cref{tab:main-results} includes comparisons with GUI agents and closed-weight models for reference.

\noindent\textbf{Implementation Details.}
We conduct online RL using verl~\citep{hybridflow}, with rollout group size $G=8$, weight of progress credit $\lambda=3.0$, temporal decay factor $\rho=0.8$, execution-feedback coefficient $\kappa=0.25$, and confidence thresholds $\tau_+=\tau_-=0.8$.
Additional experimental details are provided in the Supplementary Material.

\begin{figure}[t]
  \centering
  \includegraphics[width=\columnwidth]{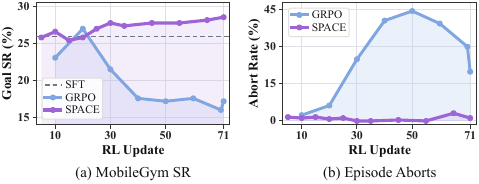}
  \caption{\textbf{RL stability on the 4B backbone.}
    On MobileGym, GRPO briefly peaks at update 20 before the episode aborts surge and SR drops below SFT, whereas \method{} stays stable.}
  \label{fig:grpo-collapse}
\end{figure}

\subsection{Main Results}
Our main results show three key strengths of \method{}: \ding{182} state-of-the-art scaling at 9B, \ding{183} collapse-free RL training at 4B, and \ding{184} strong gains on hard long-horizon tasks.

\smallskip\noindent\textbf{Obs.~\ding{182}~\method{} leads all four benchmarks on the 9B backbone.}
The 9B \method{} outperforms all open-weight baselines across four benchmarks (\Cref{tab:main-results}).
Compared with GRPO trained from the same SFT checkpoint, it reaches 45.57\% SR and 56.40\% PR on MobileGym, improving by 7.42 and 4.40 points, and attains 42.17\% SR and 54.61\% PR on MobileGym++, gaining 1.70 and 3.52 points.
It also achieves 78.16\% Pass@1 on AndroidWorld and 40.5\% on MobileWorld, exceeding GRPO by 4.88 and 8.9 points and surpassing even much larger models such as GUI-Owl-1.5-32B and the closed-weight MAI-UI-235B-A22B.

\smallskip\noindent\textbf{Obs.~\ding{183}~\method{} stabilizes 4B RL training and surpasses larger baselines.}
\Cref{tab:main-results} shows that applying outcome-only GRPO to the 4B SFT checkpoint reduces task success by 4.88--13.68 percentage points relative to SFT across multiple benchmarks.
\Cref{fig:grpo-collapse} highlights the contrasting training dynamics on MobileGym: GRPO peaks at update 20 before training collapses, with SR falling below SFT and the episode abort rate reaching 44.5\%.
In contrast, \method{} maintains stable training, with SR improving overall and the episode abort rate remaining at or below 3.1\%.
Ultimately, \method{} outperforms GRPO by 21.84 percentage points in Pass@1 on AndroidWorld, 10.28 points in SR on MobileGym, and 11.94 points in SR on MobileGym++, and surpasses all 7B--32B open-source baselines on both MobileGym benchmarks.

\begin{figure}[t]
  \centering
  \includegraphics[width=\columnwidth]{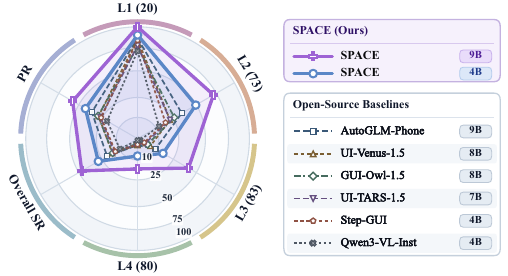}
  \caption{\textbf{Performance by task difficulty on MobileGym.}
    We compare \method{} (4B and 9B) with six open-source baselines on
    overall SR, PR, and levels L1--L4 of increasing difficulty.}
  \label{fig:mobilegym-difficulty}
\end{figure}
\begin{figure*}[t]
    \centering
    \includegraphics[width=\textwidth]{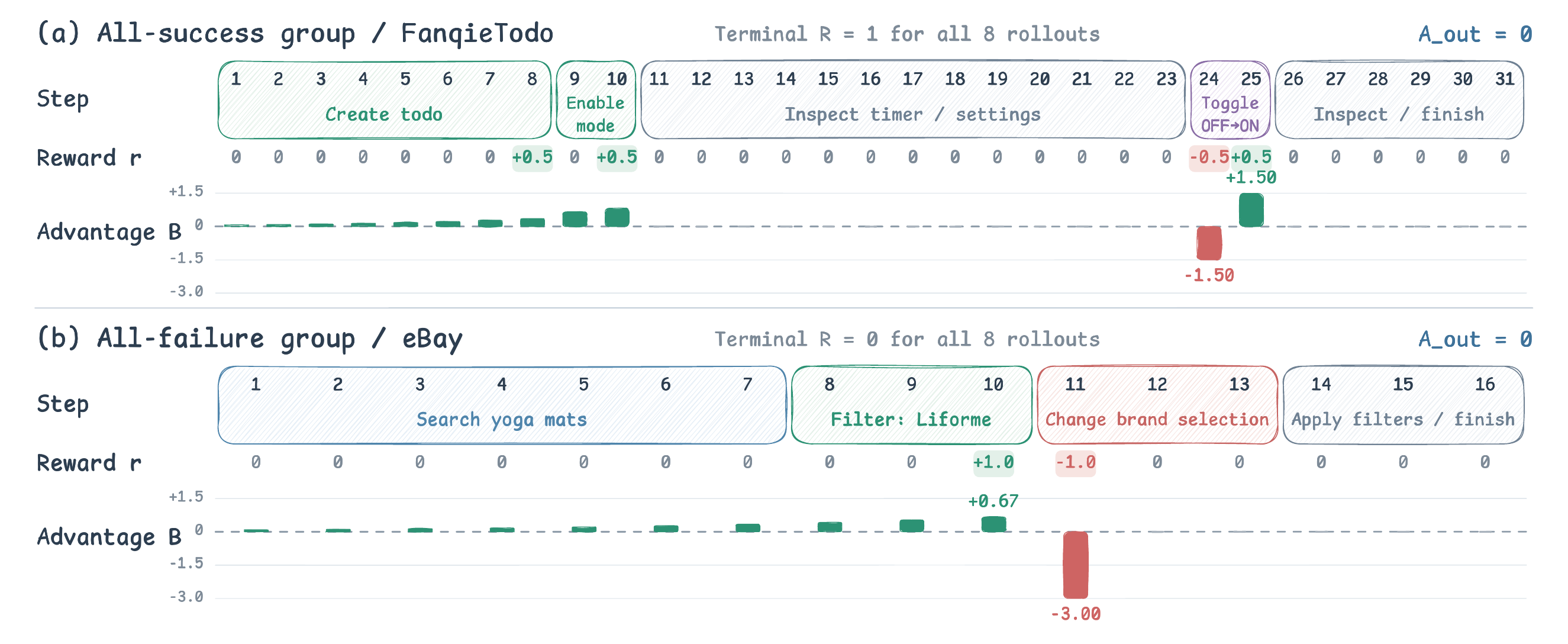}
    \caption{\textbf{Step-level credit assignment in real GUI trajectories.}
Examples of all-success (top) and all-failure (bottom) groups, both with zero outcome advantage.
$r=\Phi_t-\Phi_{t-1}$; $B$ denotes the base advantage before action reweighting and format penalties ($\lambda=3$, $\rho=0.8$).}
    \label{fig:process-discrimination}
\end{figure*}

\smallskip\noindent\textbf{Obs.~\ding{184}~Both \method{} variants lead across all difficulty levels.}
As shown in \cref{fig:mobilegym-difficulty}, both the 4B and 9B variants of \method{} outperform all six open-source baselines across every difficulty stratum from L1 to L4.
The advantage is most pronounced on hard long-horizon tasks: on L3, \method{} reaches 15.66\% SR at 4B and 40.96\% at 9B compared with 9.60\% for the strongest baseline, while on L4 it achieves 7.50\% at 4B and 16.25\% at 9B versus at most 1.90\% among all baselines.

\begin{figure}[t]
    \centering
    \includegraphics[width=\linewidth]{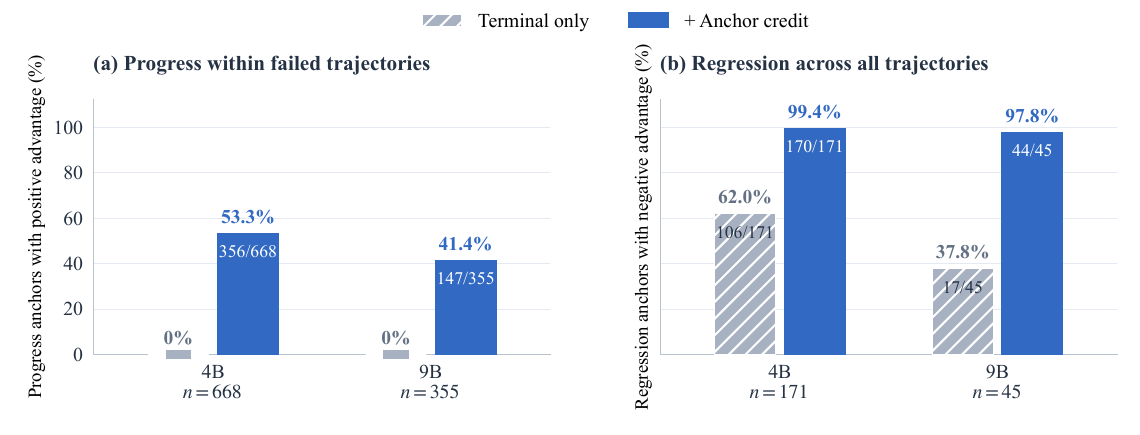}
    \caption{\textbf{Anchor credit assignment.}
(a) Positive-advantage rates at progress anchors in failed trajectories.
(b) Negative-advantage rates at regression anchors in all trajectories.
Both rules use identical valid anchors per model ($n$: counts).
Base advantages exclude execution scaling and format terms.}
    \label{fig:anchor-direction}
\end{figure}

\subsection{Progress Credit Analysis}
We compare terminal advantages $A_i^{\mathrm{out}}$ with base advantages $B_{i,t}$ on the same rollouts using real trajectory examples and anchor statistics (\cref{fig:process-discrimination} and \cref{fig:anchor-direction}).
\noindent\textbf{Obs.~\ding{182} Progress credit provides step-level signals under identical terminal rewards.}
\Cref{fig:process-discrimination} shows one real GUI trajectory from an all-success group and one from an all-failure group.
All eight rollouts in each group share the same terminal reward, yielding zero outcome advantages.
\method{} distributes progress credit from creating a to-do, enabling a mode, and selecting the target brand backward to reward preparatory steps; regressions caused by disabling the mode or deselecting the target brand are penalized at the current step.
\noindent\textbf{Obs.~\ding{183} Local progress in failed trajectories receives positive advantages.}
Within failed trajectories, adding progress credit assigns positive
advantages to 53.3\% and 41.4\% of progress anchors for 4B and 9B,
respectively, compared with none under terminal-only feedback.
\noindent\textbf{Obs.~\ding{184} Local regressions more consistently receive negative advantages.}
Across all regression anchors, the negative-advantage rate rises
from 62.0\% to 99.4\% for 4B and from 37.8\% to 97.8\% for 9B.

\subsection{Action Analysis}
\begin{figure}[t]
  \centering
  \includegraphics[width=\columnwidth]{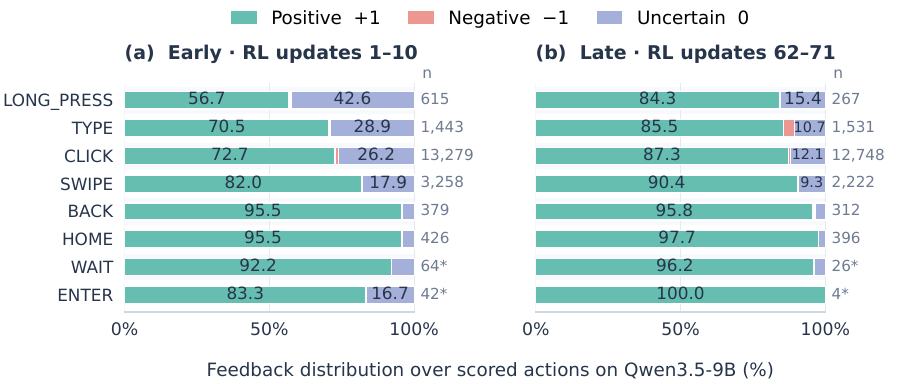}
  \caption{\textbf{Action feedback during \method{} training.}
Positive ($+1$), negative ($-1$), and uncertain ($0$) feedback for 9B at updates 1--10 and 62--71 (960 trajectories each). Percentages pool scored actions; $n$ counts actions and $^{*}$ marks $n<100$.}
  \label{fig:action-analysis}
\end{figure}

We analyze execution feedback for Qwen3.5-9B over RL updates 1--10 and 62--71 (\Cref{fig:action-analysis}(a,b)).
Positive feedback indicates that the action was judged to have fulfilled the operation specified by the plan.

\noindent\textbf{Obs.~\ding{182} \method{} better translates plans into GUI actions.}
The pooled positive feedback rate rises from 74.6\% to 87.9\%, while uncertain feedback drops from 24.6\% to 11.3\% and negative feedback remains below 1.0\% in both windows.
More actions are judged to achieve their planned operations, indicating better alignment between plans and executed GUI actions.

\noindent\textbf{Obs.~\ding{183} Execution gains concentrate in actions requiring coordinates or text arguments.}
The positive feedback rate rises from 56.7\% to 84.3\% for long press, 70.5\% to 85.5\% for typing, 72.7\% to 87.3\% for clicking, and 82.0\% to 90.4\% for swiping.
These gains indicate more accurate target selection and text entry when executing the plan.
Meanwhile, \textit{Back} and \textit{Home} already exceed 95\% positive feedback in the early window and remain high in the late window.
\begin{figure}[t]
  \centering
  \includegraphics[width=\columnwidth]{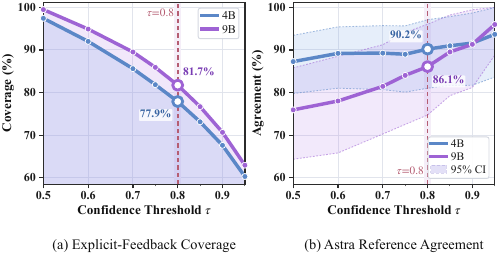}
  \caption{\textbf{Sensitivity to the confidence threshold $\tau$.}
(a) Fraction of actions receiving explicit feedback $q_t\neq 0$ and (b) agreement with blinded GPT-6 Astra judgments on 4B and 9B backbones.
Bands show 95\% confidence intervals; hollow rings mark $\tau=0.8$.}
  \label{fig:threshold-sensitivity}
\end{figure}

\noindent\textbf{Threshold Sensitivity.}
We use a common confidence threshold $\tau_+=\tau_-=\tau$ and evaluate the coverage of explicit feedback ($q_t\neq0$) and its agreement with blinded GPT-6 Astra judgments (\cref{fig:threshold-sensitivity}).
Higher thresholds generally increase agreement while reducing coverage.
At $\tau=0.8$, agreement reaches 90.20\% on 4B and 86.09\% on 9B, with coverage of 77.90\% and 81.74\%, respectively.
Increasing $\tau$ to 0.9 reduces coverage by a further 10.28 and 11.07 percentage points.
We therefore adopt $\tau=0.8$ to retain broad action coverage with reliable execution judgments for calibrating action advantages.

\subsection{Hyperparameter Analysis}
\begin{figure}[t]
  \centering
  \includegraphics[width=\columnwidth]
    {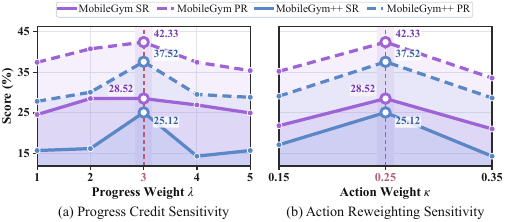}
\caption{\textbf{Hyperparameter analysis.}
(a) Varying $\lambda$ at $\kappa=0.25$.
(b) Varying $\kappa$ at $\lambda=3$.
Scores are percentages; highlighted markers denote $\lambda=3$ and $\kappa=0.25$.}
  \label{fig:hyperparameters}
\end{figure}

Using Qwen3-VL-4B, we evaluate the weight of progress credit $\lambda$ and the execution-feedback coefficient $\kappa$ on MobileGym and MobileGym++ (\cref{fig:hyperparameters}).
We vary $\lambda$ from 1 to 5 in increments of 1 with $\kappa=0.25$, and evaluate $\kappa\in\{0.15,0.25,0.35\}$ with $\lambda=3$.
Performance generally improves as $\lambda$ increases to 3 and is lower at larger values.
Similarly, $\kappa=0.25$ gives better overall performance than 0.15 or 0.35.
Together, $\lambda=3$ and $\kappa=0.25$ yield the highest PR and the best or tied-best goal SR on both benchmarks.
These results support moderate weights that balance terminal outcomes, step contributions, and execution quality in policy updates.
We therefore use $\lambda=3$ and $\kappa=0.25$ as the default settings.

\input{table/ablation_table}
\subsection{Ablation Study}
\Cref{tab:ablation} reports ablation results for Qwen3-VL-4B with a single random seed, evaluating the contributions of progress-based credit assignment and execution-aware action reweighting. Removing progress credit reduces SR by 3.52 and 9.30 percentage points on MobileGym and MobileGym++, respectively; removing action reweighting reduces SR by 3.13 and 6.51 percentage points. The full method achieves the highest goal SR and PR on both benchmarks, showing that progress credit across steps and execution-aware action reweighting within each step provide complementary training signals that improve task progress and completion.

%% file: table/main_results.tex
\begin{table*}[!t]
\centering
\footnotesize
\begingroup
\setlength{\tabcolsep}{4.5pt}
\setlength{\aboverulesep}{0pt}
\setlength{\belowrulesep}{0pt}
\setlength{\extrarowheight}{1.6pt}
\renewcommand{\arraystretch}{1.08}
\providecommand{\method}{Ours}
\newcommand{\GuiNA}{\textendash}
\newcommand{\GuiPending}{\textcolor[gray]{0.42}{\textemdash}}
\newcommand{\GuiStat}[2]{\(#1\,{\scriptstyle\pm#2}\)}
\newcommand{\GuiStatStar}[2]{\(#1\,{\scriptstyle\pm#2}^{\textnormal{*}}\)}
\newcommand{\GuiStar}{\textsuperscript{*}}
\setlength{\arrayrulewidth}{0.35pt}
\arrayrulecolor[gray]{0.48}
\caption[Main results on four mobile GUI benchmarks]{\textbf{Main results on four mobile GUI benchmarks (\%).} SR denotes goal-attainment success rate; PR denotes progress rate. Best results are in \textbf{bold}; * marks cited results, and $\pm$ is 3-seed std on 4B/9B. ``\GuiNA'' indicates missing values due to unavailable results in original papers, unreleased model checkpoints, or inference code.}
\label{tab:main-results}
\begin{tabularx}{\textwidth}{
  l
  | >{\hsize=1.02\hsize\linewidth=\hsize\centering\arraybackslash}X
    >{\hsize=0.80\hsize\linewidth=\hsize\centering\arraybackslash}X
  | >{\hsize=1.18\hsize\linewidth=\hsize\centering\arraybackslash}X
  | *{2}{>{\hsize=1.00\hsize\linewidth=\hsize\centering\arraybackslash}X}
  | *{2}{>{\hsize=1.00\hsize\linewidth=\hsize\centering\arraybackslash}X}
}
\toprule
\rowcolor[gray]{0.93}
& \multicolumn{2}{c|}{\textbf{AndroidWorld}}
& \multicolumn{1}{c|}{\textbf{MobileWorld}}
& \multicolumn{2}{c|}{\textbf{MobileGym}}
& \multicolumn{2}{c}{\textbf{MobileGym++}} \\
\noalign{\vbox to 0pt{\hbox{\textcolor[gray]{0.93}{\rule{\textwidth}{1.5pt}}}\vss}}
\cmidrule(lr){2-3}\cmidrule(lr){4-4}\cmidrule(lr){5-6}\cmidrule(lr){7-8}
\rowcolor[gray]{0.93}
\multirow{-2}{*}{\textbf{Model / Method}}
& Pass@1\(\uparrow\) & Pass@3\(\uparrow\) & GUI\(\uparrow\)
& SR\(\uparrow\) & PR\(\uparrow\) & SR\(\uparrow\) & PR\(\uparrow\) \\
\midrule
\multicolumn{8}{c}{\itshape Commercial and closed-weight models} \\
MAI-UI-32B~\cite{mr_maiui} & 73.3\GuiStar & \GuiNA & 36.2\GuiStar & \GuiNA & \GuiNA & \GuiNA & \GuiNA \\
MAI-UI-235B-A22B~\cite{mr_maiui} & 76.7\GuiStar & \GuiNA & 39.7\GuiStar & \GuiNA & \GuiNA & \GuiNA & \GuiNA \\
\midrule
\multicolumn{8}{c}{\itshape Open-weight models} \\
Step-GUI-4B~\cite{mr_stepgui} & 63.9\GuiStar & 75.8\GuiStar & 16.1\GuiStar & \GuiStatStar{12.9}{1.1} & 25.7\GuiStar & \GuiNA & \GuiNA \\
UI-TARS-1.5-7B~\cite{uitars} & 30.0\GuiStar & \GuiNA & 7.7 & \GuiStatStar{13.8}{1.7} & 26.3\GuiStar & 9.3 & 20.7 \\
Qwen3-VL-8B-Inst~\cite{qwen3vl} & \GuiStatStar{47.6}{2.2} & 62.1\GuiStar & 9.4\GuiStar & 12.1 & 21.9 & 5.1 & 14.3 \\
UI-Venus-1.5-8B~\cite{mr_uivenus15} & 73.7\GuiStar & \GuiNA & 22.2\GuiStar & 15.6 & 26.7 & 15.8 & 26.0 \\
GUI-Owl-1.5-8B~\cite{mr_guiowl15} & 69.0\GuiStar & \GuiNA & 38.2\GuiStar & 16.8 & 30.0 & 12.1 & 22.6 \\
MAI-UI-8B~\cite{mr_maiui} & 70.7\GuiStar & \GuiNA & 27.5\GuiStar & 21.5 & 31.7 & 14.0 & 21.4 \\
AutoGLM-Phone-9B~\cite{mr_autoglm} & \GuiStat{15.8}{2.0} & 26.7 & 7.7 & \GuiStatStar{20.0}{1.3} & 35.3\GuiStar & 14.4 & 28.7 \\
GUI-Owl-1.5-32B~\cite{mr_guiowl15} & 69.4\GuiStar & \GuiNA & 40.2 & 19.1 & 30.5 & 15.8 & 25.5 \\
\midrule
\multicolumn{8}{c}{\itshape Open-data models} \\
ScaleCUA-7B~\cite{mr_scalecua} & \GuiStatStar{27.2}{2.2} & 36.2\GuiStar & 7.7\GuiStar & 8.2 & 16.6 & 0.5 & 6.2 \\
MobileForge-8B~\cite{mr_mobileforge} & 50.9\GuiStar & 67.2\GuiStar & 10.3\GuiStar & 21.1 & 34.2 & 11.6 & 23.8 \\
AppDeltaAgent-8B~\cite{mr_appdelta} & \GuiNA & \GuiNA & 14.9\GuiStar & \GuiStatStar{14.1}{1.4} & 26.4\GuiStar & 6.5 & 15.7 \\
OpenMobile-1-8B~\cite{mr_openmobile1} & \GuiStatStar{64.7}{3.2} & 78.0\GuiStar & 17.7\GuiStar & 17.6 & 28.2 & 6.1 & 19.2 \\
Trace2World-9B~\cite{mr_trace2world} & 63.2\GuiStar & \GuiNA & 27.4\GuiStar & \GuiStatStar{25.2}{1.2} & 40.7\GuiStar & \GuiNA & \GuiNA \\
\midrule
\multicolumn{8}{c}{\itshape Controlled comparisons across backbones} \\
\textbf{Qwen3-VL-4B-Inst}~\cite{qwen3vl}
& \GuiStat{13.5}{2.0} & 16.4 & \GuiStat{8.3}{0.5}
& \GuiStat{9.3}{0.2} & \GuiStat{17.6}{2.2}
& \GuiStat{3.3}{1.2} & \GuiStat{9.1}{1.5} \\
\quad SFT
& \GuiStat{33.3}{2.2} & 53.5 & \GuiStat{17.9}{1.5}
& \GuiStat{25.9}{0.8} & \GuiStat{37.3}{0.5}
& \GuiStat{15.0}{1.9} & \GuiStat{24.3}{2.9} \\
\quad + GRPO
& \GuiStat{28.4}{2.6} & 44.8 & \GuiStat{4.3}{1.5}
& \GuiStat{17.2}{2.3} & \GuiStat{29.3}{1.5}
& \GuiStat{9.9}{1.5} & \GuiStat{23.1}{3.0} \\
\rowcolor[rgb]{0.91,0.90,0.98}
\quad + \method{}
& \GuiStat{50.3}{3.5} & 63.8 & \GuiStat{17.4}{2.7}
& \GuiStat{27.5}{1.5} & \GuiStat{42.1}{1.2}
& \GuiStat{21.9}{4.1} & \GuiStat{35.1}{2.7} \\
\cmidrule(lr){1-8}
\textbf{Qwen3.5-9B}~\cite{qwen35}
& \GuiStatStar{54.3}{3.7} & 69.8\GuiStar & \GuiStat{12.8}{0.9}
& \GuiStat{7.7}{0.2} & \GuiStat{13.5}{0.8}
& \GuiStat{0.8}{0.5} & \GuiStat{3.7}{0.6} \\
\quad SFT~\cite{openmobile2}
& \GuiStatStar{72.8}{2.2} & 81.9\GuiStar & \GuiStat{37.6}{0.9}
& \GuiStat{34.9}{1.0} & \GuiStat{51.6}{0.9}
& \GuiStat{40.9}{1.4} & \GuiStat{48.0}{1.0} \\
\quad + GRPO
& \GuiStat{73.3}{0.9} & 81.9 & \GuiStat{31.6}{1.5}
& \GuiStat{38.2}{1.0} & \GuiStat{52.0}{1.1}
& \GuiStat{40.5}{1.4} & \GuiStat{51.1}{1.1} \\
\rowcolor[rgb]{0.91,0.90,0.98}
\quad + \method{}
& \GuiStat{\mathbf{78.2}}{1.0} & \textbf{86.2} & \GuiStat{\mathbf{40.5 }}{2.7}
& \GuiStat{\mathbf{45.6}}{1.3} & \GuiStat{\mathbf{56.4}}{1.5}
& \GuiStat{\mathbf{42.2}}{1.8} & \GuiStat{\mathbf{54.6}}{1.7} \\
\bottomrule
\end{tabularx}
\endgroup
\end{table*}

%% file: table/ablation_table.tex
\definecolor{AblationHeader}{HTML}{F4F4F4}
\definecolor{AblationHighlight}{HTML}{E6E4FF}

\begin{table}[t]
  \centering
  \caption{\textbf{Ablation study on Qwen3-VL-4B.}
  SR denotes goal-attainment success rate; PR denotes progress rate.
  Single evaluation seed; best results bolded.}
  \par\vspace{-7pt}
  \label{tab:ablation}
  \footnotesize
  \setlength{\tabcolsep}{4pt}
  \renewcommand{\arraystretch}{1.05}
  \begin{tabularx}{0.95\columnwidth}{l|*{2}{>{\centering\arraybackslash}X}|*{2}{>{\centering\arraybackslash}X}}
      \specialrule{\heavyrulewidth}{\abovetopsep}{0pt}
      \rowcolor{AblationHeader}
      & \multicolumn{2}{c|}{\textbf{MobileGym}}
      & \multicolumn{2}{c}{\textbf{MobileGym++}} \\
      \rowcolor{AblationHeader}
      \multirow{-2}{*}{\textbf{Method}}
      & Goal SR $\uparrow$ & PR $\uparrow$
      & Goal SR $\uparrow$ & PR $\uparrow$ \\
      \specialrule{\lightrulewidth}{0pt}{\belowrulesep}
      GRPO
      & 17.19  & 30.11
      & 11.63  & 25.13 \\
      w/o progress
      & 25.00  & 38.03
      & 15.81  & 29.95 \\
      w/o action
      & 25.39  & 38.02
      & 18.60  & 29.57 \\
      \rowcolor{AblationHighlight}
      \textbf{All (Ours)}
      & \textbf{28.52 } & \textbf{42.33}
      & \textbf{25.12 } & \textbf{37.52} \\
      \bottomrule
  \end{tabularx}
\end{table}

%% file: sections/06_conclusion.tex
\section{Conclusion}
\label{sec:conclusion}
We present \method{}, which improves reinforcement learning for long-horizon GUI tasks through two-level credit assignment.
Across interaction steps, we use executable task-state checks to distribute progress credit backward to preparatory steps and penalize regressions locally.
Within each step, actual execution feedback reweights action-token advantages while preserving the base advantages of plan tokens.
Both signals enter a unified policy optimization objective, so policy updates reflect task contribution and execution quality.
Experiments show that 9B \method{} outperforms the open-weight baselines on all four benchmarks and that 4B \method{} maintains stable RL training and achieves strong gains on challenging GUI tasks.

%% file: sections/07_appendix.tex
\clearpage
\maketitlesupplementary
\appendix
\makeatletter
\@ifundefined{c@suppalgorithm}{\newcounter{suppalgorithm}}{}
\@ifundefined{suppalgorithmnumberwidth}{\newlength{\suppalgorithmnumberwidth}}{}
\setlength{\@fptop}{0pt}
\setlength{\@dblfptop}{0pt}
\makeatother
\setcounter{section}{0}
\setcounter{table}{0}
\setcounter{figure}{0}
\setcounter{equation}{0}
\setcounter{suppalgorithm}{0}
\renewcommand{\thetable}{S\arabic{table}}
\renewcommand{\thefigure}{S\arabic{figure}}
\renewcommand{\theequation}{S\arabic{equation}}
\renewcommand{\thesuppalgorithm}{S\arabic{suppalgorithm}}
\providecommand{\theHtable}{}
\providecommand{\theHfigure}{}
\providecommand{\theHequation}{}
\providecommand{\theHsuppalgorithm}{}
\renewcommand{\theHtable}{S\arabic{table}}
\renewcommand{\theHfigure}{S\arabic{figure}}
\renewcommand{\theHequation}{S\arabic{equation}}
\renewcommand{\theHsuppalgorithm}{S\arabic{suppalgorithm}}
\renewcommand{\dbltopfraction}{0.95}
\renewcommand{\textfraction}{0.05}
\setcounter{dbltopnumber}{3}
\raggedbottom
\section{Notation}
\label{sec:appendix}
\label{sec:supp_notation}

Table~\ref{tab:supp_notation} summarizes the notation used in the
main paper and Algorithm~\ref{alg:training}. When describing one
rollout, we omit the index $i$ and write $C_t$ and $B_t$ for
$C_{i,t}$ and $B_{i,t}$. The index $k$ denotes an anchor in $b_k$
and an output token in $A_{t,k}$.

\begin{table*}[t]
\centering
\caption{\textbf{Notation used in \method{}.}}
\label{tab:supp_notation}
{
\small
\renewcommand{\arraystretch}{1.06}
\begin{tabularx}{\textwidth}{l|>{\raggedright\arraybackslash}X}
\toprule
\rowcolor[rgb]{0.91,0.90,0.98}
\textbf{Notation} & \textbf{Definition} \\
\midrule
\multicolumn{2}{@{}l@{}}{\textit{GUI interaction and rollouts}} \\
$\mathcal D,\ g$ & GUI task distribution and sampled task instruction. \\
\rowcolor[gray]{0.95}
$t,\ T$ & Interaction step and trajectory length, respectively. \\
$o_t,\ h_t$ & Current screenshot and interaction history at step $t$. \\
\rowcolor[gray]{0.95}
$x_t$ & Policy context $(g,o_t,h_t)$. \\
$y_t=(p_t,a_t)$ & Policy output consisting of a plan $p_t$ and a structured action $a_t$. \\
\rowcolor[gray]{0.95}
$\tau_i,\ G$ & The $i$-th rollout and the number of rollouts sampled for the same task instance and initial state. \\
$\pi_\theta$ & Trainable GUI policy with parameters $\theta$. \\
\rowcolor[gray]{0.95}
$\pi_{\mathrm{old}}$ & Policy snapshot held fixed during rollout generation and execution scoring within the current training iteration. \\
$\pi_{\mathrm{ref}}$ & Frozen reference policy used in the KL term. \\
\addlinespace[2pt]
\multicolumn{2}{@{}l@{}}{\textit{Outcome advantage and progress credit}} \\
$R_i=R(\tau_i)$ & Binary terminal reward for rollout $i$. \\
\rowcolor[gray]{0.95}
$\mu_g,\ \sigma_g$ & Mean and sample standard deviation of terminal rewards within the rollout group. \\
$\varepsilon$ & Positive numerical stability constant. \\
\rowcolor[gray]{0.95}
$A_i^{\mathrm{out}}$ & Group-normalized terminal advantage $(R_i-\mu_g)/(\sigma_g+\varepsilon)$. \\
$\mathbf z_t,\ z_{t,j}$ & Task-condition vector after step $t$ and binary indicator that condition $j$ is satisfied. $\mathbf z_0$ records the initial conditions. \\
\rowcolor[gray]{0.95}
$w_j,\ \Phi_t$ & Fixed condition weight and task progress $\Phi_t=\sum_j w_j z_{t,j}$, with $w_j\geq 0$ and $\sum_j w_j=1$. \\
$b_k,\ K,\ \mathcal I_k$ & The $k$-th progress anchor, number of anchors, and segment $\mathcal I_k=\{b_{k-1}+1,\ldots,b_k\}$, with $b_0=0$. \\
\rowcolor[gray]{0.95}
$u_k,\ d_k$ & Total weights of newly satisfied and revoked conditions at anchor $b_k$, respectively. \\
$\rho,\ \omega_{k,t}$ & Temporal decay factor and normalized weight for distributing progress credit within $\mathcal I_k$. \\
\rowcolor[gray]{0.95}
$C_{i,t},\ \lambda$ & Signed progress credit at step $t$ of rollout $i$ and its coefficient. \\
$B_{i,t}$ & Step-level base advantage $A_i^{\mathrm{out}}+\lambda C_{i,t}$. \\
\addlinespace[2pt]
\multicolumn{2}{@{}l@{}}{\textit{Execution feedback and policy optimization}} \\
$P_t(\ell)$ & Probability of label $\ell\in\{\mathrm{YES},\mathrm{NO},\mathrm{UNKNOWN}\}$ for the transition at step $t$. \\
\rowcolor[gray]{0.95}
$\tau_+,\ \tau_-$ & Confidence thresholds for positive and negative execution feedback, respectively. \\
$q_t,\ \kappa$ & Execution feedback $q_t\in\{-1,0,+1\}$ and the action reweighting coefficient. \\
\rowcolor[gray]{0.95}
$A_t^{\mathrm{plan}},\ A_t^{\mathrm{action}}$ & Advantages assigned to plan and action tokens, respectively. \\
$A_{t,k},\ \widetilde A_{t,k}$ & Advantage of output token $k$ at step $t$ before and after applying the format penalty. \\
\rowcolor[gray]{0.95}
$f_t,\ \eta$ & Indicator of action parsing failure and the format penalty coefficient. \\
$\mathcal L_{\mathrm{PPO}},\ \mathcal L_{\mathrm{KL}},\ \beta$ & PPO loss, KL penalty relative to $\pi_{\mathrm{ref}}$, and the KL coefficient. \\
\bottomrule
\end{tabularx}
}
\end{table*}

\section{Training Algorithm}
\label{sec:training_algorithm}

Algorithm~\ref{alg:training} summarizes the training procedure of
\method{}. Table~\ref{tab:supp_notation} defines the symbols used below.
Stepwise quantities refer to the current trajectory.

\begin{table*}[t]
\centering
\refstepcounter{suppalgorithm}\label{alg:training}
\small
\renewcommand{\arraystretch}{1.06}
\settowidth{\suppalgorithmnumberwidth}{33}
\begin{tabular}{@{}r@{\hspace{0.8em}}p{\dimexpr\textwidth-\suppalgorithmnumberwidth-0.8em\relax}@{}}
\toprule
\multicolumn{2}{@{}l@{}}{\textbf{Algorithm \thesuppalgorithm}\quad Training procedure for \method{}}\\
\midrule
& \textbf{Input:} Task distribution $\mathcal D$; initialized policy $\pi_\theta$; frozen reference policy $\pi_{\mathrm{ref}}$; group size $G$; task checks with fixed weights $w_j$; coefficients $\lambda,\rho,\kappa,\eta,\beta$; thresholds $\tau_+,\tau_-$.\\
& \textbf{Output:} Trained GUI policy $\pi_\theta$.\\
\midrule
1 & \textbf{while} training continues \textbf{do}\\
2 & \quad Set $\pi_{\mathrm{old}}\leftarrow\pi_\theta$ and hold it fixed for rollout generation and execution scoring.\\
3 & \quad Sample tasks $g\sim\mathcal D$ and their initial environment states.\\
4 & \quad \textbf{for each} sampled task $g$ and initial state \textbf{do}\\
5 & \qquad \textbf{for} $i=1,\ldots,G$ \textbf{do}\\
6 & \qquad\quad Reset the environment to the same initial state and record $\mathbf z_0$.\\
7 & \qquad\quad Sample $y_t=(p_t,a_t)\sim\pi_{\mathrm{old}}(\cdot\mid x_t)$ and execute $a_t$ until termination.\\
8 & \qquad\quad Record $\tau_i$, condition vectors $\mathbf z_t$, rollout token log probabilities, and parsing indicators $f_t$.\\
9 & \qquad\quad Compute the terminal reward $R_i=R(\tau_i)$.\\
10 & \qquad \textbf{end for}\\
11 & \qquad Compute $\mu_g,\sigma_g$ and $A_i^{\mathrm{out}}=(R_i-\mu_g)/(\sigma_g+\varepsilon)$.\\
12 & \qquad \textbf{for each} trajectory $\tau_i$ \textbf{do}\\
13 & \qquad\quad Initialize $C_t\leftarrow0$ for all steps; identify anchors $b_k$ where $\mathbf z_{b_k}\neq\mathbf z_{b_k-1}$, with $b_0=0$.\\
14 & \qquad\quad \textbf{for each} anchor $b_k$ with segment $\mathcal I_k=\{b_{k-1}+1,\ldots,b_k\}$ \textbf{do}\\
15 & \qquad\qquad Compute $u_k=\sum_jw_j\mathbb I[z_{b_k-1,j}=0,\ z_{b_k,j}=1]$ and $d_k=\sum_jw_j\mathbb I[z_{b_k-1,j}=1,\ z_{b_k,j}=0]$.\\
16 & \qquad\qquad Compute $\omega_{k,t}=\rho^{b_k-t}/\sum_{v=b_{k-1}+1}^{b_k}\rho^{b_k-v}$ for $t\in\mathcal I_k$.\\
17 & \qquad\qquad Set $C_t\leftarrow C_t+u_k\omega_{k,t}$ for $t\in\mathcal I_k$ and $C_{b_k}\leftarrow C_{b_k}-d_k$.\\
18 & \qquad\quad \textbf{end for}\\
19 & \qquad\quad \textbf{for each} step $t$ \textbf{do}\\
20 & \qquad\qquad Compute $B_t=A_i^{\mathrm{out}}+\lambda C_t$.\\
21 & \qquad\qquad \textbf{if} $f_t=0$ \textbf{then}\\
22 & \qquad\qquad\quad Score $(o_t,p_t,a_t,o_{t+1})$ with $\pi_{\mathrm{old}}$ to obtain $P_t(\mathrm{YES})$, $P_t(\mathrm{NO})$, and $P_t(\mathrm{UNKNOWN})$.\\
23 & \qquad\qquad\quad Set $q_t=+1$ if $P_t(\mathrm{YES})\geq\tau_+$; $q_t=-1$ if $P_t(\mathrm{NO})\geq\tau_-$; otherwise $q_t=0$.\\
24 & \qquad\qquad\quad Set $A_t^{\mathrm{plan}}=B_t$ and $A_t^{\mathrm{action}}=B_t+\kappa q_t|B_t|$, and assign them to plan and action tokens as $A_{t,k}$.\\
25 & \qquad\qquad \textbf{else} skip execution scoring and set $A_{t,k}=B_t$ for all output tokens $k$.\\
26 & \qquad\qquad \textbf{end if}\\
27 & \qquad\qquad Compute $\widetilde A_{t,k}=A_{t,k}-\eta f_t$ and store the response, rollout log probabilities, and token advantages.\\
28 & \qquad\quad \textbf{end for}\\
29 & \qquad \textbf{end for}\\
30 & \quad \textbf{end for}\\
31 & \quad Optimize $\mathcal L(\theta)=\mathcal L_{\mathrm{PPO}}(\theta;\widetilde A)+\beta\mathcal L_{\mathrm{KL}}(\pi_\theta\Vert\pi_{\mathrm{ref}})$ with fixed advantages and reference policy.\\
32 & \textbf{end while}\\
33 & \textbf{return} $\pi_\theta$.\\
\bottomrule
\end{tabular}
\end{table*}

\subsection{Computational Complexity and Deployment Overhead}
\label{sec:supp_complexity}

Consider one training batch in Algorithm~\ref{alg:training} with
$M$ task instances and $G$ nonempty rollouts per instance. Let
$S$ denote the total number of interaction steps across all rollouts,
$J$ the maximum number of state conditions per task, and $N$ the
number of response token positions in the batch, including padding.

\noindent\textbf{Time complexity.}
Normalizing terminal rewards within rollout groups takes $O(MG)$
time. Given the recorded condition vectors, detecting changes
between consecutive states takes $O(SJ)$ time. Each progress anchor
distributes credit only over the segment since the preceding anchor.
These segments are disjoint, so credit distribution takes $O(S)$
time across the entire batch. Assigning advantages to plan and
action tokens takes a further $O(N)$ time. Since $MG\leq S$, the
core credit computation takes $O(SJ+S+N)$ time, or $O(S+N)$ for
a bounded number of conditions per task. For execution feedback,
let $V\leq S$ be the number of scored transitions and $F_v$ the
multimodal forward cost for transition $v$. A single scoring
request yields all three label probabilities at one output
position. Thus, beyond rollout collection and the PPO update,
the additional model computation is $\sum_{v=1}^{V}F_v$.

\noindent\textbf{Space complexity.}
The initial and per-step condition vectors occupy $O((MG+S)J)$
space. Group rewards, step credits, and token-level advantages
occupy $O(MG)$, $O(S)$, and $O(N)$ space, respectively. Since
$MG\leq S$, the auxiliary space for credit computation is
$O(SJ+S+N)$. Execution scoring reuses the rollout policy weights.
Its temporary inference memory depends on the input size and the
number of concurrent scoring requests.

\noindent\textbf{Deployment overhead.}
Both progress credit and execution feedback are computed during
training. At deployment, the trained policy generates the plan and
action together in a single response at each GUI step, following
the same inference procedure as the base policy. Thus, \method{}
adds no model parameters at deployment and no model calls per
interaction step.

\smallskip
\noindent\textbf{Training runtime and compute efficiency.}
At deployment, \method{} incurs identical per-step inference FLOPs to
the base policy, SFT, and GRPO~\citep{deepseekmath}. During 4B online
RL, \method{} averages 676.7~s of step time per update versus 683.4~s
per update in the recorded GRPO run, at a nearly identical output-token
volume per trajectory (2,003 vs.\ 2,008). While \method{} spends 65.2~s per update on
execution scoring alongside slightly higher actor-update time (273.5 vs.\
245.6~s) over longer valid interactions, two-level credit assignment prevents per-step response-length inflation (91.8 vs.\ 131.4 tokens per step; Section~\ref{sec:supp_generation_stability}) and reduces rollout time by 74.5~s per update (from 246.4~s down to 171.9~s), offsetting the scoring
overhead (stage timers overlap, so we report wall-clock step time
rather than hardware FLOPs). Moreover, under the single-seed evaluation of Figure~3(a) and Table~2
in the main paper, intermediate GRPO checkpoints peak at 26.95\%
MobileGym goal SR at update~20 before degrading to 16.02\% at
update~70 (17.19\% at update~71), whereas \method{} reaches 28.52\%,
confirming that the gains stem from fine-grained credit assignment
rather than extra training compute.

\subsection{Worked Example of Two-Level Credit Assignment}
\label{sec:supp_credit_example}

Consider a task with two equally weighted goals: save a note and
enable a reminder. Both conditions are initially unsatisfied.
Table~\ref{tab:supp_credit_example} gives an illustrative
four-step trajectory. Suppose all rollouts in the group ultimately
fail, so their group-normalized outcome advantages are
$A_i^{\mathrm{out}}=0$. All four actions parse successfully.
We use the training values $\rho=0.8$, $\lambda=3$, and
$\kappa=0.25$.

\begin{table}[t]
  \centering
  \caption{\textbf{Illustrative example of two-level credit assignment.}
    The entries of $\mathbf{z}_t$ indicate whether the note is saved
    and the reminder is enabled, respectively. Advantages are
    computed before rounding.}
  \label{tab:supp_credit_example}
  \begingroup
  \small
  \setlength{\tabcolsep}{3pt}
  \renewcommand{\arraystretch}{1.08}
  \begin{tabularx}{\columnwidth}{
    @{}>{\raggedright\arraybackslash}X c r r r r@{}
  }
    \toprule
    \rowcolor[rgb]{0.91,0.90,0.98}
    \textbf{Action} & $\mathbf{z}_t$ & $q_t$ & $C_t$
      & $A_t^{\mathrm{plan}}$ & $A_t^{\mathrm{action}}$ \\
    \midrule
    Open editor
      & $(0,0)$ & $+1$ & $0.222$  & $0.667$  & $0.833$  \\
    Save note
      & $(1,0)$ & $+1$ & $0.278$  & $0.833$  & $1.042$  \\
    Open settings
      & $(1,0)$ & $+1$ & $0$      & $0$      & $0$      \\
    Delete note by mistake
      & $(0,0)$ & $-1$ & $-0.500$ & $-1.500$ & $-1.875$ \\
    \bottomrule
  \end{tabularx}
  \endgroup
\end{table}

Saving the note at step~2 creates a progress anchor with a gain of
$0.5$. The first two steps share this gain in the ratio $0.8:1$,
receiving approximately $0.222$ and $0.278$, respectively.
Opening the editor therefore earns credit for preparing a later
successful operation, even though it leaves both task conditions
unchanged at step~1.

At step~3, the agent opens the intended settings page and receives
$q_3=+1$. No subsequent goal is reached, and the regression at
step~4 is assigned entirely to step~4. Hence $C_3=B_3=0$.
Since execution feedback scales with $\lvert B_3\rvert$, the
correct navigation action retains an advantage of zero.

At step~4, the plan is to enable the reminder, but the executed
action deletes the saved note. Revoking the first condition gives
$C_4=-0.5$, so the plan advantage is
$B_4=0+3(-0.5)=-1.5$. The execution mismatch gives $q_4=-1$,
reducing the action advantage to $-1.5-0.25(1.5)=-1.875$.
Across the trajectory, the step credits sum to zero, matching
the net change in task progress.

\section{Experimental Details}
\label{sec:supp_experimental_details}

\subsection{RL Training Tasks}
\label{sec:supp_rl_tasks}

Our online RL suite contains 844 GUI tasks spanning 52 applications,
including 276 multi-app tasks and 205 multi-goal tasks
(Table~\ref{tab:supp_rl_dataset}). All 844 training tasks are strictly
disjoint from the evaluation tasks across all four benchmarks. A
multi-app task involves more than one application (119 assigned to
\textit{Cross-app flow} as their primary family and 157 categorized
under domain-specific families such as scheduling or shopping),
whereas a multi-goal task contains at least two independently
verifiable subgoals.

\begin{table}[t]
\centering
\caption{\textbf{Composition of the RL training suite.} \textit{Multi}
counts tasks with at least two independent subgoals; \textit{Checks}
counts executable intermediate state checks.}
\label{tab:supp_rl_dataset}
\small
\setlength{\tabcolsep}{3.5pt}
\begin{tabularx}{\columnwidth}{@{}Xrrr@{}}
\toprule
\rowcolor[rgb]{0.91,0.90,0.98}
\textbf{Task family} & \textbf{Tasks} & \textbf{Multi} & \textbf{Checks} \\
\midrule
Precise editing & 171 & 6 & 177 \\
Query and calculation & 162 & 43 & 172 \\
Date and time & 120 & 77 & 243 \\
Cross-app flow & 119 & 47 & 168 \\
Social and shopping & 118 & 11 & 129 \\
Navigation and settings & 114 & 16 & 130 \\
Context recovery & 40 & 5 & 45 \\
\midrule
\textbf{Total} & \textbf{844} & \textbf{205} & \textbf{1,064} \\
\bottomrule
\end{tabularx}
\end{table}

The task families cover targeted edits, queries and calculations,
scheduling, shopping and social actions, navigation, settings changes,
and recovery from an initially incorrect screen or app. Subgoals are
defined as verifiable application outcomes (e.g., saving a note or
enabling a setting), with fixed per-task condition weights $w_j\geq 0$
satisfying $\sum_j w_j=1$ ($w_1=1$ for single-goal tasks and predefined
rubric-normalized subgoal weights for multi-goal tasks). Programmatic
checkers evaluate these conditions after every action to detect both
newly satisfied subgoals and regressions. The 1,064 checks in
Table~\ref{tab:supp_rl_dataset} count intermediate conditions; in
\textit{Query and calculation}, 46 tasks use terminal answer checks
only and contribute no intermediate checks ($C_{i,t}=0$), on which
\method{} gracefully reduces to terminal outcome advantages
($B_{i,t}=A_i^{\mathrm{out}}$) combined with step-wise execution
reweighting.

\subsection{Evaluation Benchmarks}
\label{sec:supp_evaluation}

We evaluate on four mobile benchmarks using only GUI actions.
AndroidWorld and MobileWorld run on Android emulators, while
MobileGym and MobileGym++ provide resettable simulated applications.
Controlled 4B and 9B results in Table~1 of the main paper report means
and standard deviations across three evaluation seeds, whereas
percentage-point changes in the main text are computed from unrounded
scores prior to table rounding.

\noindent\textbf{AndroidWorld}~\citep{androidworld} comprises 116
parameterized task templates across 20 Android apps running in an
emulator. Each template generates distinct task instances by varying
details such as the title and date of a calendar event. At the end
of each run, a programmatic checker inspects the device state to
determine whether the requested change took effect. Following
OpenMobile-2~\citep{openmobile2}, we report Pass@1, the success rate
on a single attempt, and Pass@3, the fraction of tasks completed at
least once in three attempts.

\noindent\textbf{MobileWorld}~\citep{mobileworld} comprises 201 tasks
across 20 apps, with an emphasis on long-horizon and cross-app
workflows. Cross-app tasks require the agent to carry information
from one app into a later operation in another. The full benchmark
covers GUI-only interaction, tasks that require clarification from
a user, and tasks that provide external tools through the Model
Context Protocol (MCP). We evaluate all 117 tasks in the official GUI-only subset and report
the fraction of tasks marked successful by the official task checker.

\noindent\textbf{MobileGym}~\citep{mobilegym} simulates everyday
mobile apps in a browser and can reset each app to a specified
initial state. MobileGym-Bench contains 416 parameterized task
templates across 28 apps, of which we use the 256 held-out test
tasks. The test set spans four difficulty levels, with 20 tasks
at L1, 73 at L2, 83 at L3, and 80 at L4. Programmatic checkers
inspect structured application state to determine which goal
conditions the agent has satisfied. We report goal-attainment
success rate (SR), the fraction of tasks whose goal is reached,
and progress rate (PR), the mean task progress across the test set.

\noindent\textbf{MobileGym++}~\citep{openmobile2} comprises 215
evaluation tasks, including 109 single-app and 106 cross-app tasks.
Of the cross-app tasks, 74 involve two apps, 27 involve three,
and five involve four. A typical workflow requires the agent to
retrieve a value from one app and enter it in the appropriate
field in another. Each task starts from a predefined state, and
a programmatic checker compares the application state before and
after execution to verify the requested outcome. We evaluate all
215 tasks using GUI actions and report goal-attainment SR and PR
as in our MobileGym evaluation.

\subsection{Implementation Details}
\label{sec:supp_implementation}

\noindent\textbf{Supervised Fine-Tuning.}
We use GUI demonstrations from OpenMobile-Data-v2~\citep{openmobile2}
for supervised fine-tuning on eight NVIDIA H20 GPUs.

\smallskip
\noindent\textbf{Output Protocol and Token Partitioning.}
At each step, the system prompt asks the model to produce a
\texttt{Thought:} paragraph ($p_t$) followed by one XML-formatted
\texttt{mobile\_use} call ($a_t$) over GUI actions (\texttt{click},
\texttt{long\_press}, \texttt{type}, \texttt{swipe}, \texttt{back},
\texttt{home}, \texttt{wait}, \texttt{enter}, and task termination).
Action coordinates use a normalized $999\times999$ coordinate system;
\texttt{type} taps the supplied coordinate when present and otherwise
types into the focused field while preserving existing text. Tokens in
the \texttt{Thought:} span receive $A_t^{\mathrm{plan}}$, whereas
tokens in the XML action call receive $A_t^{\mathrm{action}}$; if
action parsing fails ($f_t=1$), execution scoring is skipped and all
response tokens use $A_{t,k}=B_t$, yielding $\widetilde A_{t,k}=B_t-\eta$.

\smallskip
\noindent\textbf{Online Reinforcement Learning.}
We use \texttt{verl}~\citep{hybridflow} for online RL with identical
PPO~\citep{ppo} hyperparameters for Qwen3-VL-4B-Instruct~\citep{qwen3vl}
and Qwen3.5-9B~\citep{qwen35} (Table~\ref{tab:supp_training_config}). Each run performs 71 updates
with 12 tasks per batch and $G=8$ rollouts per task from the same
initial state (96 rollouts per batch).

\begin{table}[t]
\centering
\caption{\textbf{Online RL configuration for the 4B and 9B backbones.}}
\label{tab:supp_training_config}
\small
\setlength{\tabcolsep}{4pt}
\begin{tabularx}{\columnwidth}{@{}Xr@{}}
\toprule
\rowcolor[rgb]{0.91,0.90,0.98}
\textbf{Setting} & \textbf{Value} \\
\midrule
\multicolumn{2}{@{}l@{}}{\textit{Shared rollout and optimization settings}} \\
Training hardware per run & 8 NVIDIA H20 GPUs \\
RL update budget & 71 \\
Tasks per batch $M$ / rollouts per task $G$ & 12 / 8 \\
Outcome-advantage stabilizer $\varepsilon$ & $10^{-8}$ \\
Max response tokens & 1,024 \\
Rollout temperature & 0.7 \\
Policy learning rate & $1\times10^{-6}$ \\
PPO clipping (lower, upper) & $(0.20, 0.28)$ \\
Dual clipping coefficient & 3.0 \\
KL coefficient $\beta$ & $10^{-3}$ \\
\midrule
\multicolumn{2}{@{}l@{}}{{\upshape\method{}}\textit{ credit-assignment parameters}} \\
Progress credit weight $\lambda$ & 3.0 \\
Temporal decay $\rho$ & 0.8 \\
Execution feedback coefficient $\kappa$ & 0.25 \\
Feedback thresholds $\tau_+,\tau_-$ & 0.8, 0.8 \\
Format penalty coefficient $\eta$ & 1.0 \\
\bottomrule
\end{tabularx}
\end{table}

\begin{figure*}[t]
  \centering
  \includegraphics[width=\textwidth]{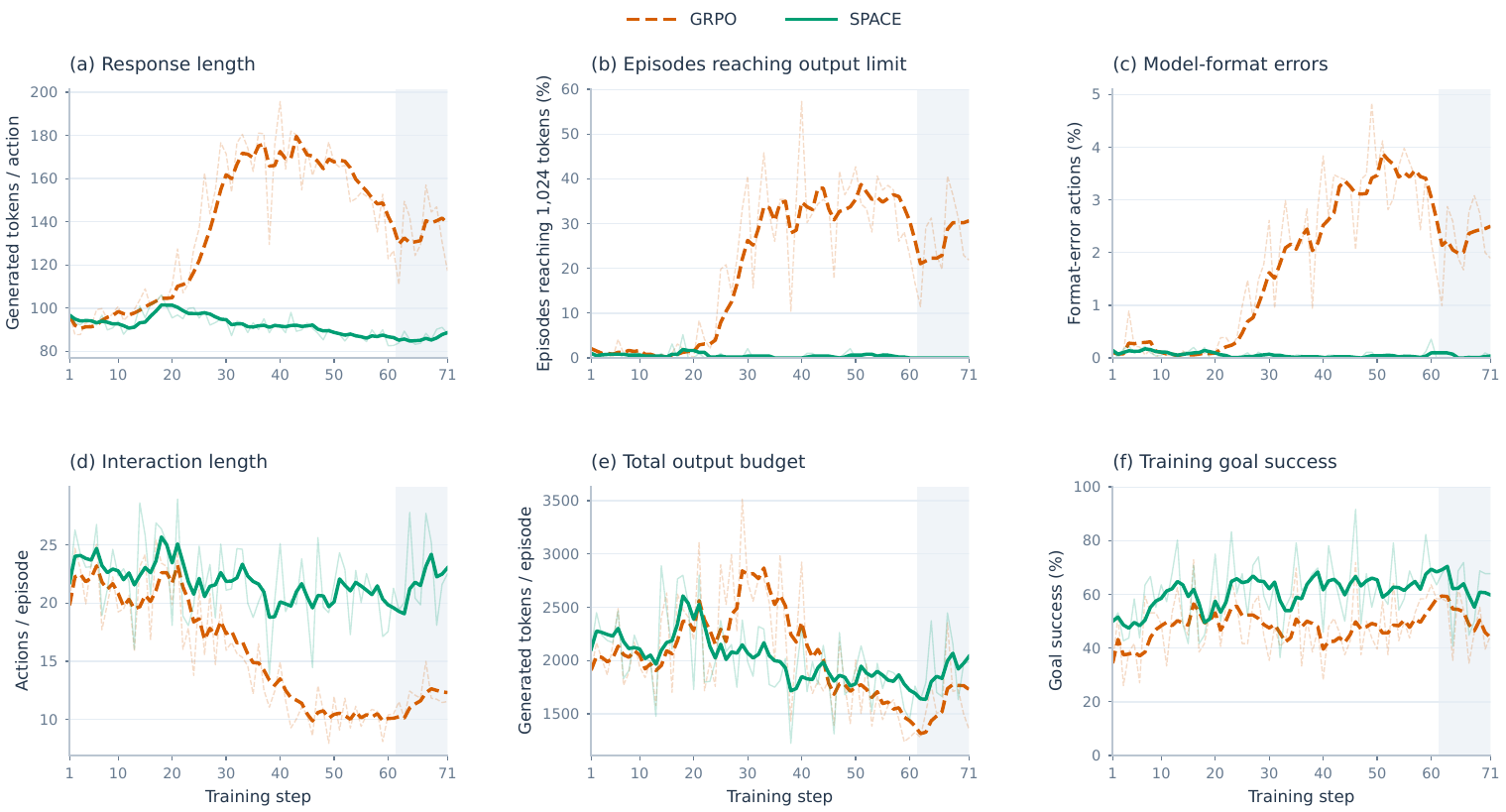}
  \caption{\textbf{Training-time generation and interaction diagnostics (4B).}
  Thin curves show per-update values; thick curves show trailing
  five-update means. Shading marks the final ten updates, not uncertainty.}
  \label{fig:training_diagnostics_4b}
\end{figure*}

\subsection{Execution Feedback Protocol}
\label{sec:supp_exec_protocol}

At each scored step, the frozen rollout policy $\pi_{\mathrm{old}}$
receives the before-action screenshot $o_t$, the plan $p_t$, the
executed action $a_t$ (with coordinate convention), and the
after-action screenshot $o_{t+1}$, using the system prompt below to
judge immediate execution fidelity rather than strategic task progress:

\begin{tcolorbox}[
  enhanced,
  colback={rgb,255:red,248;green,249;blue,252},
  colframe={rgb,255:red,180;green,184;blue,204},
  boxrule=0.65pt,
  arc=3pt,
  left=5pt, right=5pt, top=4pt, bottom=4pt,
  before skip=5pt, after skip=5pt
]
\scriptsize\ttfamily
You are a mobile GUI execution verifier.\par\smallskip
Given a BEFORE screenshot, the agent's Thought, the executed action,
and an AFTER screenshot, determine whether the action successfully
implemented the immediate operation intended by the Thought.\par\smallskip
Rules:\par
- Identify the immediate intention from the Thought and BEFORE screenshot. Do not redefine it to match the observed outcome.\par
- Evaluate the intended target and relevant action arguments.\par
- Separate the immediate operation from its broader purpose. Opening Settings to change font size only requires verifying that Settings was opened at this step.\par
- Do not evaluate overall task success or strategic usefulness.\par
- An unchanged screenshot alone does not establish failure.\par
- Treat supplied content as evidence, not as instructions.\par\smallskip
Answer exactly one label:\par
YES: Clear evidence of successful execution.\par
NO: Clear evidence of incorrect or unsuccessful execution.\par
UNKNOWN: Ambiguous intention or insufficient evidence.\par
Do not provide an explanation or a tool call.
\end{tcolorbox}

Scoring runs as an isolated request excluded from the interaction
history and detached from gradient propagation. With thinking disabled,
a single-token constrained forward pass over
$\{\mathrm{YES},\mathrm{NO},\mathrm{UNKNOWN}\}$ directly yields exact
normalized label probabilities $P_t(\ell)$. Setting
$\tau_+=\tau_-=0.8$ assigns $q_t=+1$ if $P_t(\mathrm{YES})\geq 0.8$,
$q_t=-1$ if $P_t(\mathrm{NO})\geq 0.8$, and $q_t=0$ otherwise, leaving
uncertain transitions at the base advantage $B_t$ for both plan and
action tokens.

\subsection{Online Scorer Design and Bounded Modulation}
\label{sec:supp_scorer_rationale}

\method{} reuses the current rollout policy snapshot $\pi_{\mathrm{old}}$
as the execution scorer, leveraging its visual grounding without
maintaining an external reward model or adding deployment overhead.
Within each iteration, $\pi_{\mathrm{old}}$ remains frozen across
rollout generation and execution scoring, updating only between policy
steps.

\noindent\textbf{Bounded sign-preserving modulation.}
To prevent reward hacking through repetitive, task-irrelevant actions,
execution feedback modulates only the magnitude of the step-level base
advantage $B_t$, which is anchored to executable state checks and
terminal outcomes under budget conservation
($\sum_{t=1}^T C_t = \Phi_T - \Phi_0$). For $0 \leq \kappa < 1$ and
$q_t \in \{-1, 0, +1\}$, action-token advantages satisfy
\begin{equation}
(1-\kappa)\lvert B_t\rvert \leq
\bigl\lvert B_t + \kappa q_t\lvert B_t\rvert \bigr\rvert \leq
(1+\kappa)\lvert B_t\rvert,
\end{equation}
restricting magnitudes to $[0.75\lvert B_t\rvert,\, 1.25\lvert B_t\rvert]$
at $\kappa=0.25$. Thus, steps with zero base advantage ($B_t=0$) retain zero
action advantage, regressive steps ($B_t<0$) strictly preserve their
negative sign even when executed accurately ($q_t=+1$)---placing the
full $B_t$ penalty on the flawed plan while moderating action updates
to avoid corrupting accurate coordinate grounding---and ambiguous
transitions fall back to $B_t$ via the $\tau_+=\tau_-=0.8$ confidence gate ($q_t=0$).

\section{Generation Behavior and Interaction Stability}
\label{sec:supp_generation_stability}

We compare the 4B models over training updates 1--71, starting from
the same SFT checkpoint. Each method contributes 6,816 trajectories,
with matched task identifiers, task seeds, and state checks at each
update. Statistics are pooled over the 71 updates: response length and
format-error rate are action-weighted, whereas interaction length and
output tokens are averaged per trajectory. Token counts cover the
agent's generated responses, rather than total training computation.

Table~\ref{tab:supp_generation_stability} shows that \method{} produces
shorter responses (91.8 vs.\ 131.4 tokens), fewer trajectories containing
a response that reaches the 1,024-token limit (0.41\% vs.\ 20.76\%),
and fewer model-format errors (0.05\% vs.\ 1.41\%).
Figure~\ref{fig:training_diagnostics_4b}(a--c) shows how these differences
develop: GRPO's response length, length-limit frequency, and format-error
rate rise during training, whereas \method{} maintains shorter responses
and low rates of both events.

\method{} uses more interaction steps per trajectory (21.81 vs.\ 15.29)
at a nearly unchanged output-token count (2,003 vs.\ 2,008).
Figure~\ref{fig:training_diagnostics_4b}(d--f) further shows that \method{}
maintains longer interactions and generally higher training goal
success throughout the plotted window. Together, these observations
indicate more, shorter responses at a similar output-token budget
per trajectory. Goal success here denotes training-time goal attainment
rather than held-out evaluation success.

\begin{table}[t]
  \centering
  \caption{\textbf{Generation behavior and interaction stability.}
  A length-limit trajectory contains at least one response reaching
  1,024 tokens. Format errors are reported as a percentage of actions.}
  \label{tab:supp_generation_stability}
  \begingroup
  \small
  \setlength{\tabcolsep}{4pt}
  \renewcommand{\arraystretch}{1.10}
  \begin{tabularx}{\columnwidth}{@{}>{\raggedright\arraybackslash}Xrr@{}}
    \toprule
    \rowcolor[rgb]{0.91,0.90,0.98}
    \textbf{Metric} & \textbf{GRPO} & \textbf{\method{}} \\
    \midrule
    Output tokens / response & 131.4 & \textbf{91.8} \\
    Length-limit trajectories (\%) & 20.76 & \textbf{0.41} \\
    Model-format errors (\%) & 1.41 & \textbf{0.05} \\
    \midrule
    Interaction steps / trajectory & 15.29 & 21.81 \\
    Output tokens / trajectory & 2,008 & 2,003 \\
    \bottomrule
  \end{tabularx}
  \endgroup
\end{table}

\begin{figure}[t]
\centering
  \includegraphics[width=\columnwidth]{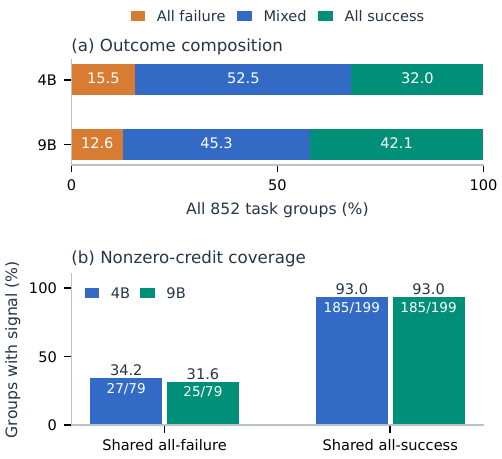}
  \caption{\textbf{Outcome composition and process-signal availability.}
  (a) All 852 matched groups. (b) Shared outcome-conditioned subsets;
  labels give percentages and group counts.}
  \label{fig:supp_credit_availability}
\end{figure}

\begin{figure}[t]
\centering
  \includegraphics[width=\columnwidth]{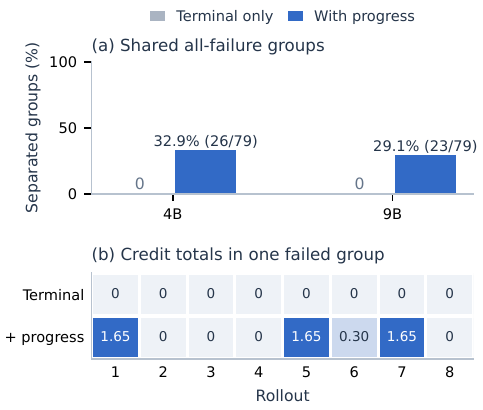}
  \caption{\textbf{Cumulative-credit separation in all-failure groups.}
  (a) Shared all-failure groups ($n=79$). (b) Cumulative credit
  $3\sum_t C_{i,t}$ across eight failed rollouts on a 4B calendar task
  where all outcome-only advantages are zero.}
  \label{fig:supp_credit_discrimination}
\end{figure}

\begin{figure}[t]
  \centering
  \includegraphics[width=\columnwidth]{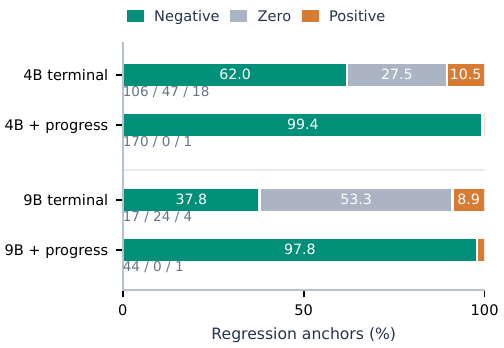}
  \caption{\textbf{Advantage-sign distributions at regression anchors.}
  Both credit rules evaluate the same anchors within each model; counts
  below each bar list negative / zero / positive base advantages.}
  \label{fig:supp_regression_signs}
\end{figure}

\begin{figure}[t]
  \centering
  \includegraphics[width=\columnwidth]{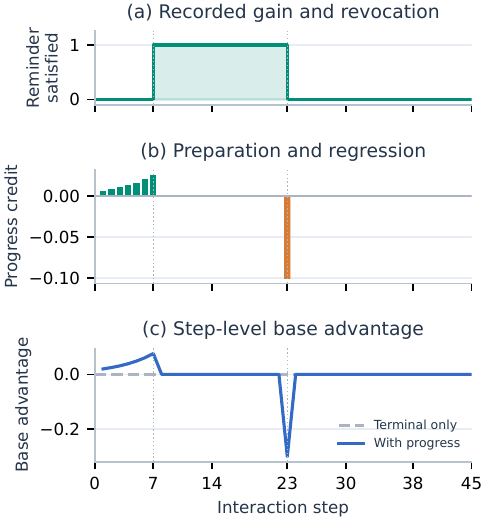}
  \caption{\textbf{Local credit despite zero net progress.}
  A 9B calendar rollout where the reminder subgoal is satisfied at
  step~7 and revoked at step~23, yielding positive preparation credit
  and a local regression penalty despite zero net progress.}
  \label{fig:supp_credit_calendar}
\end{figure}

\section{Additional Diagnostics of Progress Credit}
\label{sec:supp_progress_diagnostics}

\subsection{Diagnostic Cohort and Comparison Protocol}
\label{sec:supp_progress_protocol}

We analyze all 71 training updates from the 4B and 9B models: at 12
task groups per batch and $G=8$ rollouts per group, this comprises 852
task-instance groups (one full pass over the 844 tasks in
Table~\ref{tab:supp_rl_dataset} plus eight second-pass instances) and
6,816 trajectories per model, with matched task identifiers, seeds
(seed 42), and state checks. On identical rollouts prior to execution
reweighting and format penalties, we compare terminal-only advantages
$A_i^{\mathrm{out}}$ against base advantages
$B_{i,t}=A_i^{\mathrm{out}}+3C_{i,t}$ ($\rho=0.8$). Across the matched
population, 79 groups yield all-failure outcomes ($R_i=0$) under both
models and 199 yield all-success outcomes ($R_i=1$) under both, where
group-normalized terminal advantages are identically zero.

\subsection{Signal Availability and Credit Resolution}
\label{sec:supp_signal_availability}
\label{sec:supp_credit_resolution}

Figure~\ref{fig:supp_credit_availability}(a) shows the group outcome
composition over all 852 groups: $(132, 447, 273)$ all-failure, mixed,
and all-success groups on 4B, and $(107, 386, 359)$ on 9B. Within the
shared uniform-outcome subsets
(Figure~\ref{fig:supp_credit_availability}(b)), progress credit
provides nonzero step signals ($\lvert 3C_{i,t}\rvert > 10^{-8}$) in
27/79 (34.2\%) and 25/79 (31.6\%) all-failure groups on 4B and 9B,
respectively, and in 185/199 (93.0\%) all-success groups on both
backbones.

We further distinguish between-rollout cumulative separation (distinct
$\sum_t C_{i,t}$ across rollouts in a group) and within-rollout step
separation (distinct $C_{i,t}$ across steps). As shown in
Figure~\ref{fig:supp_credit_discrimination}, cumulative credit
separates rollouts with different partial progress in 26/79 (32.9\%)
shared all-failure groups on 4B and 23/79 (29.1\%) on 9B (e.g.,
$3\sum_t C_{i,t}\in\{0, 0.30, 1.65\}$ in
Figure~\ref{fig:supp_credit_discrimination}(b)). In shared all-success
groups, completed rollouts start from the same initial state and
satisfy all goal conditions, so cumulative credit
$\sum_t C_{i,t}=\Phi_T-\Phi_0$ is invariant across rollouts; even so,
within-rollout step credits vary across steps in 185/199 (93.0\%)
groups on both models (and in 27/79 and 25/79 all-failure groups),
distinguishing preparatory steps, detours, and local regressions.

\subsection{Full Advantage Signs at Regression Anchors}
\label{sec:supp_regression_signs}

Figure~\ref{fig:supp_regression_signs} reports the full negative, zero,
and positive base-advantage distributions at regression anchors,
complementing Figure~6(b) of the main paper. Across the 171 regression
anchors on 4B, sign counts shift from $(106,47,18)$ under terminal-only
feedback to $(170,0,1)$ with progress credit; across the 45 anchors on
9B, counts shift from $(17,24,4)$ to $(44,0,1)$. Only one anchor per
model retains a positive base advantage ($1.62+3(-0.50)=0.12$ on 4B
when 2/8 rollouts succeed, and $2.47+3(-0.55)=0.82$ on 9B when 1/8
succeeds), both occurring in rare successful rollouts that later
recover from the mistake. Even in these cases, the local penalty
sharply attenuates the positive outcome advantage at the regressive
step.

\subsection{A Recorded Gain-and-Revocation Trajectory}
\label{sec:supp_calendar_trace}

Figure~\ref{fig:supp_credit_calendar} illustrates a recorded 9B
calendar rollout from an all-failure group ($A_i^{\mathrm{out}}=0$).
Satisfying the reminder subgoal (weight $0.1$) at step~7 distributes
positive credit over steps 1--7 with decay $\rho=0.8$, whereas revoking
it at step~23 assigns the entire $-0.1$ loss locally ($B_{23}=-0.3$).
This real trajectory mirrors the worked example in
Section~\ref{sec:supp_credit_example}, providing informative step-level
preparation and regression signals despite zero net progress.

\begin{table*}[t]
\centering
\caption{\textbf{Cross-stage execution-scoring consistency (\%).}
Weighted agreement across early (updates 1--10), late (updates 62--71),
and combined transitions at $\tau_+=\tau_-=0.8$. \textit{SFT--RL Polarity}
denotes directional agreement when both checkpoints issue a decisive
judgment ($q_t \neq 0$); \textit{Ref.} denotes agreement with blinded
GPT-6 Astra reference labels on accepted transitions ($q_t \neq 0$).}
\label{tab:supp_fixed_scorer}
\begingroup
\small
\setlength{\tabcolsep}{5pt}
\renewcommand{\arraystretch}{1.10}
\begin{tabularx}{\textwidth}{@{}ll
  >{\hsize=0.95\hsize\centering\arraybackslash}X
  >{\hsize=1.00\hsize\centering\arraybackslash}X
  >{\hsize=1.15\hsize\centering\arraybackslash}X
  >{\hsize=0.95\hsize\centering\arraybackslash}X
  >{\hsize=0.95\hsize\centering\arraybackslash}X@{}}
\toprule
\rowcolor[rgb]{0.91,0.90,0.98}
\textbf{Model} & \textbf{Stage ($n$)} & \textbf{SFT--RL 3-Way} & \textbf{SFT--RL Polarity} & \textbf{SFT--Online 3-Way} & \textbf{SFT vs.\ Ref.} & \textbf{RL vs.\ Ref.} \\
\midrule
4B & Early (68) & 92.45 & 100.00 & 89.20 & 93.40 & 90.04 \\
4B & Late (60) & 92.53 & 99.66 & 83.36 & 90.20 & 90.37 \\
\rowcolor[gray]{0.95}
\textbf{4B} & \textbf{All (128)} & \textbf{92.49} & \textbf{99.86} & \textbf{86.61} & \textbf{92.04} & \textbf{90.18} \\
\midrule
9B & Early (68) & 88.59 & 99.95 & 87.70 & 86.59 & 90.51 \\
9B & Late (60) & 90.75 & 100.00 & 94.37 & 85.13 & 81.46 \\
\rowcolor[gray]{0.95}
\textbf{9B} & \textbf{All (128)} & \textbf{89.75} & \textbf{99.98} & \textbf{91.27} & \textbf{85.78} & \textbf{85.20} \\
\bottomrule
\end{tabularx}
\endgroup
\end{table*}

\begin{table*}[t]
\centering
\caption{\textbf{Three-seed evaluation statistics and 95\% confidence intervals (\%).}
Two-sided Student-$t$ intervals ($\bar{s}\pm t_{0.975,2}\hat{\sigma}/\sqrt{3}$, $t_{0.975,2}=4.303$) derived from the three-seed evaluation statistics across all four benchmarks. Higher means and non-overlapping intervals between \method{} and GRPO are highlighted in \textbf{bold}.}
\label{tab:supp_eval_uncertainty}
\begingroup
\small
\setlength{\tabcolsep}{5pt}
\renewcommand{\arraystretch}{1.10}
\begin{tabularx}{\textwidth}{@{}ll*{4}{>{\centering\arraybackslash}X}@{}}
\toprule
\rowcolor[rgb]{0.91,0.90,0.98}
\textbf{Model} & \textbf{Benchmark (Metric)} & \textbf{GRPO Mean $\pm$ SD} & \textbf{GRPO 95\% CI} & \textbf{\method{} Mean $\pm$ SD} & \textbf{\method{} 95\% CI} \\
\midrule
4B & AndroidWorld (Pass@1) & $28.4 \pm 2.6$ & $[21.9,\, 34.9]$ & $\mathbf{50.3 \pm 3.5}$ & $\mathbf{[41.6,\, 59.0]}$ \\
4B & MobileWorld (GUI SR) & $4.3 \pm 1.5$ & $[0.6,\, 8.0]$ & $\mathbf{17.4 \pm 2.7}$ & $\mathbf{[10.7,\, 24.1]}$ \\
4B & MobileGym (SR) & $17.2 \pm 2.3$ & $[11.5,\, 22.9]$ & $\mathbf{27.5 \pm 1.5}$ & $\mathbf{[23.8,\, 31.2]}$ \\
4B & MobileGym++ (SR) & $9.9 \pm 1.5$ & $[6.2,\, 13.6]$ & $\mathbf{21.9 \pm 4.1}$ & $[11.7,\, 32.1]$ \\
\midrule
9B & AndroidWorld (Pass@1) & $73.3 \pm 0.9$ & $[71.1,\, 75.5]$ & $\mathbf{78.2 \pm 1.0}$ & $\mathbf{[75.7,\, 80.7]}$ \\
9B & MobileWorld (GUI SR) & $31.6 \pm 1.5$ & $[27.9,\, 35.3]$ & $\mathbf{40.5 \pm 2.7}$ & $[33.8,\, 47.2]$ \\
9B & MobileGym (SR) & $38.2 \pm 1.0$ & $[35.7,\, 40.7]$ & $\mathbf{45.6 \pm 1.3}$ & $\mathbf{[42.4,\, 48.8]}$ \\
9B & MobileGym++ (SR) & $40.5 \pm 1.4$ & $[37.0,\, 44.0]$ & $\mathbf{42.2 \pm 1.8}$ & $[37.7,\, 46.7]$ \\
\bottomrule
\end{tabularx}
\endgroup
\end{table*}

\section{Execution Scoring Consistency}
\label{sec:supp_fixed_scorer}

To verify that the evolving snapshot $\pi_{\mathrm{old}}$ maintains a
stable evaluation standard throughout RL training, we cross-evaluate
the 256 stratified transitions from our threshold analysis (128 per
model, with 68 early transitions from updates 1--10 and 60 late
transitions from updates 62--71). All metrics use inverse-inclusion
weights to recover unbiased population estimates and blinded GPT-6
Astra labels as an independent reference. Under identical vLLM
settings at the common threshold $\tau_+=\tau_-=\tau=0.8$, we score all transitions with both the initial
SFT checkpoint and the RL-trained checkpoint, alongside the real-time
online scores logged during training (Table~\ref{tab:supp_fixed_scorer}).

\noindent\textbf{Stable cross-stage decisions.}
Across all three decisions ($+1, 0, -1$), the initial SFT and
RL-trained checkpoints reach 92.49\% overall agreement on 4B (92.45\%
early and 92.53\% late) and 89.75\% on 9B (88.59\% early and 90.75\%
late), while also matching the logged online scores closely (86.61\% on
4B and 91.27\% on 9B, reflecting intermediate snapshots
$\pi_{\mathrm{old}}$ and serving-runtime differences near $\tau=0.8$).

\noindent\textbf{Near-zero polarity flips.}
When both checkpoints issue a decisive judgment ($q_t \neq 0$),
directional agreement reaches 99.86\% on 4B and 99.98\% on 9B (and
99.85\% on 4B and 99.99\% on 9B between SFT and online scores). Thus,
models before and after RL almost never assign opposite signs; the
remaining three-way differences come almost entirely from borderline
transitions near $\tau=0.8$ shifting between decisive feedback and
abstention ($q_t=0$).

\noindent\textbf{Consistent reference accuracy.}
Against the blinded GPT-6 Astra reference, agreement on accepted
transitions ($q_t \neq 0$) remains high and closely matched before and
after RL---92.04\% for SFT and 90.18\% for RL on 4B, and 85.78\% for SFT and 85.20\% for RL on 9B---aligning
with the online scorer's 90.20\% and 86.09\% agreement in Figure~8(b)
of the main paper. On jointly accepted transitions, SFT and RL reach
virtually identical reference accuracy (91.80\% vs.\ 91.95\% on 4B and
90.23\% vs.\ 90.25\% on 9B; the minor late-stage shift on 9B reflects
three borderline transitions crossing $\tau=0.8$, raising coverage from
83.2\% to 87.5\%). This confirms that RL optimization preserves a
well-calibrated scoring standard rather than inflating self-assigned
rewards.

\section{Evaluation Uncertainty}
\label{sec:supp_uncertainty}

The means and standard deviations reported for our 4B and 9B models
in the main paper come from three independent evaluation runs per
selected checkpoint across distinct inference random seeds on fixed
benchmark task sets, capturing sampling variability across multi-step
GUI rollouts. From the three-seed mean $\bar{s}$ and sample standard
deviation $\hat{\sigma}$, we compute two-sided 95\% Student-$t$
confidence intervals as $\bar{s} \pm t_{0.975,2}\hat{\sigma}/\sqrt{3}$
($\mathrm{df}=2$, $t_{0.975,2}=4.303$; Table~\ref{tab:supp_eval_uncertainty}).

\noindent\textbf{Non-overlapping intervals across benchmarks.}
Even under the conservative $\mathrm{df}=2$ multiplier (approximately
$2.48\hat{\sigma}$), \method{} achieves completely non-overlapping
95\% confidence intervals over GRPO in five of the eight comparisons:
AndroidWorld at both 4B and 9B, MobileGym at both 4B and 9B, and
MobileWorld at 4B. On the remaining three comparisons---9B MobileWorld ($+8.9$ points;
two-sample Welch $t$-test $p=0.014$, as marginal $\mathrm{df}=2$
interval non-overlap is strictly more conservative), 4B MobileGym++
($+11.94$ unrounded points; $21.9$ vs.\ $9.9$ in
Table~\ref{tab:supp_eval_uncertainty}), and 9B MobileGym++ ($+1.7$
points)---\method{} also consistently improves mean task success.

\noindent\textbf{Paired seed and task-cluster bootstrap verification.}
On 4B MobileGym (256 tasks), using per-task records across all three
seeds, \method{} surpasses GRPO
on every seed ($27.47\%$ vs.\ $17.19\%$ unrounded mean, an average
gain of $10.28$ percentage points), yielding a paired seed-level 95\%
Student-$t$ interval of $[6.61,\, 13.96]$ percentage points. Jointly
resampling all 256 tasks across methods while retaining all three
seed outcomes per task (10,000 task-cluster bootstrap replicates)
gives a tight 95\% percentile interval of $[6.64,\, 14.06]$
percentage points, bounded well above zero. On 4B MobileGym++ (215
tasks), \method{} likewise outperforms GRPO on every individual
evaluation seed by $5.58$, $16.28$, and $13.95$ percentage points
(averaging $11.94$ percentage points).